\documentclass[sigconf,nonacm]{acmart}
\usepackage{pdfpages}
\usepackage{booktabs}
\usepackage{array}
\usepackage[ruled,noend]{algorithm2e}
\definecolor{piece}{HTML}{B8560F}
\DontPrintSemicolon
\SetAlFnt{\small}
\SetAlCapFnt{\small}
\SetAlCapNameFnt{\small}
\SetArgSty{textnormal}
\SetKwComment{piece}{}{}

\SetCommentSty{piecefont}
\usepackage{apeironpanel}

\acmConference[GECCO '27]{Genetic and Evolutionary Computation Conference}{July 12--16, 2027}{Krak\'ow, Poland}
\acmYear{2027}

\begin{document}

\title{The Language Model Proposes, the Swarm Refines: Automated Design of Optimization Algorithms}
\author{Camilo Chac\'on Sartori}
\orcid{0000-0002-8543-9893}
\email{camilo.chacon@apeironagents.tech}
\affiliation{\institution{Apeiron Intelligence}\country{Spain}}

\begin{abstract}
Language models can write optimization algorithms, but in the usual loop every change costs a call. We present SwarmRefine, which separates writing from refining: the model only proposes algorithms, and a swarm of agents---programs with no language model, one per core---refines them without another call. The agents repair what does not run, test promising algorithms more and search their parameter values, first apart, then together. On the BBOB functions in 5 dimensions, with the same model and number of calls, its final algorithms score higher than LLaMEA's: by 22\,\% with 72 agents, and by 12\,\% with only 3, in about the same processor hours. With 72, they also score significantly above LLaMEA-HPO's. Ablations on the same answers of the model show what the swarm adds: the final score is higher with it than without it in every run, and significantly lower if the 72 agents never work together. It also refines algorithms that were not written for it: from those of each LLaMEA run, it returns one that scores higher than the run's final one. These results show that writing an algorithm and this kind of refining can be decoupled, with a gain in the final score.
\end{abstract}



\maketitle

\section{Introduction}
\label{sec:introduction}
An optimization algorithm is made of many decisions. Its designer picks a structure, such as how a population moves or when a search starts again, and then the values of the parameters that the structure needs. Large Language Models (LLMs) can now take part in this work: given a description of the problem, they write the code of a complete algorithm. LLaMEA, for example, puts an LLM inside an evolutionary loop~\cite{vanstein2025}.

In LLaMEA the model both writes and refines: the best algorithm goes back to it with its score, and the next call asks for a better one. Therefore, every change costs a call, whether of the structure or of one parameter value. LLaMEA-HPO moves part of that work elsewhere, since an automatic configurator tunes the parameters of one algorithm at a time, but the model still receives the best one back and changes its code~\cite{vanstein2026}. However, a machine has dozens of processor cores, and all of them could test algorithms and search their parameter values side by side. We ask whether an algorithm has to go back to the model at all, or whether those cores, working together, can do the rest.

In this work, we present SwarmRefine, which divides the design of an algorithm in two. The model only writes: every call sends the same description of the task, with no score, no error and no earlier algorithm in it. Therefore, 100 calls ask for 100 algorithms, whereas LLaMEA spends them on a first one and 99 changes of the best so far. The refining belongs to a swarm of agents---small processes, one on each core---and none of it costs a call. An agent contains no language model: it is an ordinary program that follows fixed rules and learns from the tests which algorithms and values work. By refining we mean all the work that turns 100 answers, many of them broken, into one algorithm: to try to repair those that do not run, to find which ones deserve more tests, to improve their parameter values, to combine what each agent found, and to select the one that is returned. The structure, repairs aside, stays as the model wrote it. Although the word swarm now also names systems of language models that exchange messages~\cite{zhuge2024gptswarm}, we use it in its older sense, that of swarm intelligence: many agents that follow a few simple rules and interact~\cite{garnier2007}. Where particles or ants search for solutions of a problem, our agents search for algorithms and for the values of their parameters. All our agents follow the same rules and none directs the others; a separate process runs the comparisons that select among what they found. They interact through what each leaves for the rest: an algorithm that one repairs is open to all, further tests select the algorithm that they all work on together, and in a common record each agent starts from the parameter values that others found.

SwarmRefine follows five principles, carried out by six pieces. The model proposes algorithms (\emph{Write}). The agents repair what does not run (\emph{Repair}), choose where the next tests go (\emph{Choose}), search the parameter values (\emph{Change}) and pool what each one found on one selected algorithm (\emph{Join}). Finally, the one that is returned is selected on instances that no agent used (\emph{Compare}). No rule is specific to a benchmark, since the task enters through its description and a test that can give new instances.

On the BBOB functions in 5 dimensions, with the same model and number of calls, the final algorithms of SwarmRefine score 22\,\% higher than those of LLaMEA and 17\,\% higher than those of LLaMEA-HPO. SwarmRefine trades processor time for tokens, since the refining passes from the model to the agents: with 72 of them, a run takes about 14 times the processor hours of LLaMEA and fewer tokens. With only 3 agents, in about the processor hours of LLaMEA, it still scores 12\,\% higher. The agents work first apart and then together, and with 72 of them the score is significantly lower if they never join, or if every call is made at the start and they join after 3 minutes.

With the same answers of the model, the final score is higher with the swarm than without it in each of our 20 runs, by 17\,\% on average. Separately, to see whether the swarm also refines what another system wrote, we gave it the algorithms of each of 20 runs of LLaMEA. In all of them, the algorithm that it returns scores higher than LLaMEA's own final one, by 16\,\% on average.

Our contributions are the following:
\begin{enumerate}
\item We separate the writing of an algorithm from its refining: the language model only writes, and no later change costs a call.
\item We present SwarmRefine, a swarm that does all the refining: it repairs algorithms that do not run, chooses among the ones that do, searches their parameter values, first apart and then together, and selects the final one on instances that no agent used.
\item We measure, on the same answers of the model, what the swarm and each of its pieces add. The mean score rises with each piece, significantly for Choose, Change, Join and Compare, and with more agents, mainly up to 18.
\item With the same model and 100 calls each, the final algorithms of SwarmRefine score higher than those of LLaMEA and LLaMEA-HPO on the 24 BBOB functions in 5 dimensions, where all were designed, and than LLaMEA's in 10.
\end{enumerate}

\section{Related Work}
\label{sec:related}
Automating the design of heuristics is older than language models. Hyper-heuristics search a space of heuristics instead of solutions~\cite{burke2013}, configurators build algorithms from a template of components~\cite{bezerra2016}, and genetic programming repairs programs, guided by a test suite~\cite{legoues2012}. Some of our principles are older too: subpopulations can evolve apart and then be joined~\cite{affenzeller2009}, and the instances used to select a configuration give a biased estimate of its cost~\cite{hutter2009}.

Language models have been given both jobs that SwarmRefine separates, the writing and the refining. Often the model is a variation operator, the step of a search that makes a new candidate from the ones at hand. A tutorial classifies these operators by two features: what the prompt is conditioned on and what survives the call~\cite{chaconsartori2026operators}. It can also be called only before the search: in a hybrid for influence maximization in social networks, it returns ten values that guide a genetic algorithm, which then searches with no more calls~\cite{chaconsartori2025joinforces}. In SwarmRefine the model writes whole algorithms.

One line of work starts from an existing algorithm. For example, \texttt{irace-evo} extends irace, which sets the parameter values of a given algorithm~\cite{lopezibanez2016}, so that a model also changes its code~\cite{chaconsartori2025iraceevo}. 

In a second line the model writes the algorithm itself. FunSearch pairs a model with an evaluator in an evolutionary procedure that improves one function inside a given program~\cite{romeraparedes2024funsearch}, while EoH evolves heuristics as pairs of an idea in natural language and its code~\cite{liu2024eoh}. LLaMEA puts the model inside an evolutionary loop that generates metaheuristics and refines them from their scores and from the errors they raise~\cite{vanstein2025}. LLaMEA-HPO separates the two kinds of search: the model proposes the code, and SMAC, an automatic configurator, tunes its parameters one algorithm at a time~\cite{vanstein2026}. SwarmRefine also leaves the parameters to the processors. However, while SMAC works inside the loop of the model, our agents work on many algorithms at once, repair those that fail and choose among them.  BAG builds on LLaMEA and obtains a better average rank than LLaMEA; it gives the model known algorithms, CMA-ES among them, and designs a separate algorithm for each function~\cite{huang2026bag}, whereas SwarmRefine gives it none and designs one for all 24. Steered LLaMEA steers the activations of the model inside LLaMEA's loop~\cite{vanstein2026steering}, and CogOptGen uses a loop with repair and external knowledge~\cite{zhao2027cogoptgen,zhao2026cogoptgendata}. In both, the model still refines.  The study of Steered LLaMEA also finds that ``the error trace tells the model what to fix, while the score of a single parent tells it nothing that it uses''~\cite[p.~6]{vanstein2026steering}. In SwarmRefine, in contrast, the score goes to the agents, which use it to decide what to test and what to keep.

The swarm has older relatives. In asynchronous teams, autonomous agents change one another's results, kept in shared memories~\cite{talukdar1998}. However, those agents are known algorithms that work on the solutions of one problem, whereas ours work on algorithms that a model wrote. Teams of language-model agents can also organize themselves around a shared log of experiments, although they call the model as they work~\cite{gao2026autoscientists}.

\begin{figure}[t]
\includegraphics[width=\columnwidth]{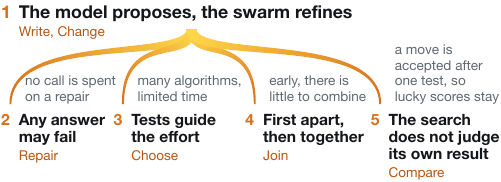}
\caption{The five principles of SwarmRefine. \normalfont Under each, the pieces that carry it out. A thick line leads to a principle that follows from the one above it and gives the reason.}
\label{fig:principles}
\end{figure}

\section{SwarmRefine}
\label{sec:quorum}
To say how SwarmRefine refines algorithms that a model wrote, we borrow the terms of algorithm configuration~\cite{lopezibanez2016}. An \emph{algorithm} $a$ is a program written by the model, divided into \emph{components}, which are functions that share one memory. Its \emph{parameters} are numerical constants in its code, and a \emph{configuration} $\theta$ gives a value to each of them. The search of the swarm moves only these values, while the rest of the code changes only in a repair. Therefore, the agents search over pairs $(a,\theta)$, and the objective is the expected score of the pair over problem instances. A \emph{move} makes a configuration from its \emph{parent}, and the \emph{final algorithm} is the pair returned.

SwarmRefine receives three inputs from its user: the agents $N$, the calls $B$ and the time of the search $T$. We define a swarm as $N \geq 3$, because a move combines up to three configurations, and with three agents each can come from a different one. While the upper limit is the number of cores, we use from 3 to 72.

\subsection{Design Principles}
\label{sec:principles}
What the swarm does with these inputs follows from five principles, which Figure~\ref{fig:principles} draws, each with the pieces, in italics below, that carry it out.

\begin{enumerate}
\item \textbf{The model proposes, the swarm refines.} A call asks for a new algorithm (\emph{Write}), never for a search over its parameters, because the agents do that search, from the values that the model wrote (\emph{Change}). 
\item \textbf{Any answer may fail.} When an algorithm does not run, the agent that receives it tries to repair it without another call (\emph{Repair}). If it stays broken, it is discarded, and the swarm goes on with the others.
\item \textbf{Tests guide the effort.} With many algorithms and limited time, an agent more often starts from the configurations whose scores, with their uncertainty, promise more (\emph{Choose}).
\item \textbf{First apart, then together.} Early there is little to combine, so each agent follows a line of its own. When the last answer has been tested, all combine on one selected algorithm what each one found (\emph{Join}).
\item \textbf{The search does not judge its own result.} Lucky scores stay in the search, which is why the last word goes to instances that no agent used (\emph{Compare}).
\end{enumerate}

\begin{figure*}
\includegraphics{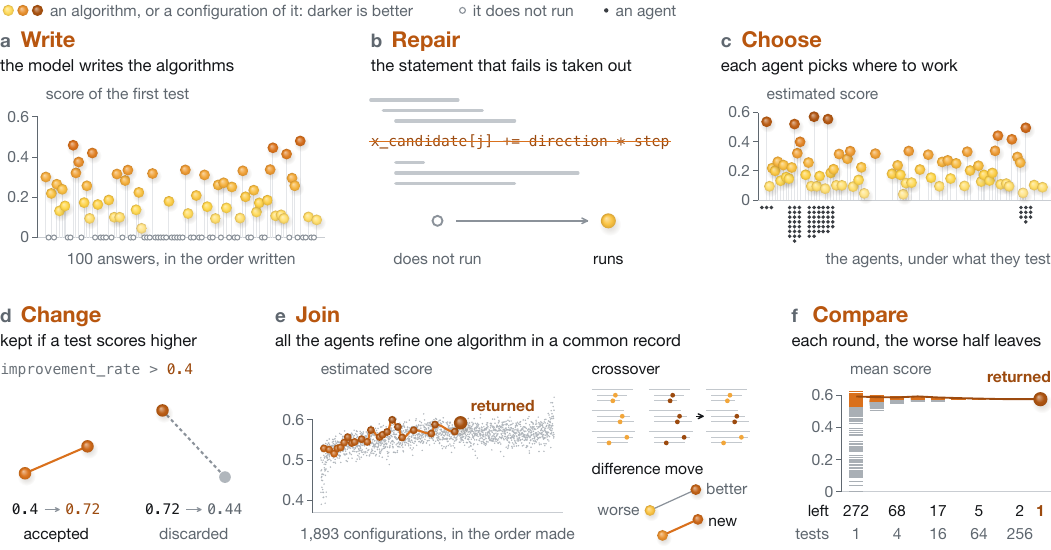}
\caption{SwarmRefine by its pieces. \normalfont One run with 72 agents, as an example. Each panel shows tests of its own. (b)~One of the 15 repaired, of the 47 that did not run. (c)~When the agents stop working apart. (d)~Two changes picked because they are clear, each on its own instance. (e)~In colour, the configuration returned and the 22 that led to it. The bars of code and the two moves are drawn; the rest is recorded.}
\label{fig:overview}
\end{figure*}

\noindent SwarmRefine differs from LLaMEA and LLaMEA-HPO in who does each task, and Table~\ref{tab:tasks} puts the three side by side: in LLaMEA and LLaMEA-HPO the best algorithm goes back to the model, while in SwarmRefine nothing does. Algorithm~\ref{alg:method} writes these principles as steps, and Figure~\ref{fig:overview} follows one run from the calls to the final algorithm. The examples below come from it.

\begin{table}[t]
\caption{Who does each task. \normalfont In SwarmRefine nobody changes the structure of an algorithm after the answer, apart from what Repair takes out or adds to make it run.}
\label{tab:tasks}
\footnotesize
\setlength{\tabcolsep}{3pt}
\begin{tabular}{@{}>{\raggedright\arraybackslash}p{0.25\linewidth}>{\raggedright\arraybackslash}p{0.22\linewidth}>{\raggedright\arraybackslash}p{0.23\linewidth}>{\raggedright\arraybackslash}p{0.22\linewidth}@{}}
\toprule
 & LLaMEA & LLaMEA-HPO & SwarmRefine \\
\midrule
Writes the algorithm & The model & The model & The model \\
Changes its structure & The model & The model & Nobody \\
Sets its parameters & The model & SMAC & The agents \\
Repairs what fails & The model, with a call, until one runs & The same & An agent \\
Model receives back & Best code, score or error & Best code, score or error, parameters & Nothing \\
A call asks for & First an algorithm, then changes of the best & The same, with ranges & A new algorithm \\
\bottomrule
\end{tabular}
\end{table}

\subsection{The test}
\label{sec:test}
In those steps every decision rests on the same measurement. A \emph{test} runs a configuration once on each of the 24 noiseless BBOB functions~\cite{hansen2021coco}, on one instance of each, through IOHexperimenter~\cite{denobel2024ioh}, with 10{,}000 evaluations in 5 dimensions. Its score is the measure of LLaMEA~\cite{vanstein2025}, the area over the convergence curve (AOCC), averaged over the functions. It goes from 0 to 1, and higher is better. The number of the instance also fixes the random seed, so the difference between two configurations tested on one instance is a paired one. Each agent runs its tests on its own core, in a separate process, so one that hangs or fails does not stop the agent.

Two rules of SwarmRefine hold in every run of an algorithm, in tests and final scoring. First, a point outside the bounds is clipped to them before it is evaluated. Second, an algorithm that returns, or raises an error, before its evaluations are spent is started again with the rest, unless its first start made no evaluation.

\begin{algorithm}[t]
\caption{SwarmRefine}
\label{alg:method}
\KwIn{a language model, $N \geq 3$ agents, $B$ calls, time $T$}
\KwOut{the final algorithm $(a,\theta)$}
\BlankLine
\textbf{apart}, each of the $N$ agents repeats until every answer is tested\;
\Indp
\eIf{a call to the model is due}{
  $(a,\theta) \gets$ a complete algorithm from the model\piece*[r]{Write}
  \textbf{if} its code does not run \textbf{then} repair it\piece*[r]{Repair}
  \textbf{if} it runs \textbf{then} it enters with the score of one test\;
}{
  choose $a$, then a configuration $\theta$ of it\piece*[r]{Choose}
  $\theta' \gets \theta$ with one parameter moved\piece*[r]{Change}
  compare $\theta$ and $\theta'$ on one instance; accept $\theta'$ if higher\;
  update the estimates\;
}
\Indm
\BlankLine
\textbf{select} $a^{*}$: sequential halving of the best $\theta$ of each $a$\;
\BlankLine
\textbf{together}: a common record starts with $a^{*}$'s initial $\theta$ and each agent's best; repeat until $T$\piece*[r]{Join}
\Indp
choose a configuration $\theta$ of the common record\;
$\theta' \gets$ crossover or difference move of $\theta$\;
compare $\theta$ and $\theta'$ on one instance; accept $\theta'$ if higher\;
update the estimates\;
\Indm
\BlankLine
\textbf{return} the winner of a last sequential halving\piece*[r]{Compare}
\end{algorithm}

However, a test fails when more than half of its runs end in an error, as soon as one run ends without evaluating the function, or when a run or the test takes too long (Table~S16). The sections and tables numbered with an S are in the supplementary material.

\subsection{The calls to the model}
The algorithms that are tested come from the model, and every call sends the same text, with a random seed of its own. It holds the task---the functions, their dimension and bounds, the budget of evaluations and how a run is scored---and the form of the answer, in 4 to 8 components, the units that a crossover exchanges later, but nothing about earlier results. Section~S1.1 gives it in full. It asks for an algorithm that adapts while it runs, and its constants are the parameters that the swarm searches. For example, call 18 of the run in Figure~\ref{fig:overview} brought back a differential evolution with a local search, in six components.

We spread the calls over the run, more of them early than late: a free agent makes a call whenever one is needed to spend the remaining ones in half of the time left.

\subsection{Repair}
\label{sec:repair}
A call does not always bring back an algorithm that runs: almost half of the answers of our runs with the model did not pass their first test. The agent that receives one of them tries to repair it. While an answer with no readable code is discarded, in the others the error says where to look. If an attribute is missing, the agent creates it with a simple value, and if a statement fails, or uses a name that is not allowed, it takes the statement out. Moreover, when that statement is a condition, the agent also tries never taking its branch and, for an \texttt{if}, always taking it. For example, one algorithm of that run stopped at a condition that read a counter under a wrong name. With that branch never taken, its first score was the second highest of all.

Each repair is tested, and if one or more of them run, the one with the highest score enters the swarm. If none does, those that stop with another error are repaired in turn. The attempt lasts at most as long as the model took to write the answer. Repair edits statements, as the program repair system Kali does~\cite{qi2015}, but an algorithm only has to run.

\subsection{Apart: Choose and Change}
\label{sec:apart}
An algorithm that runs enters the swarm with its initial configuration, the one that the model wrote, and the score of one test. All the agents share it with that score, so any of them can work on what another one received or repaired. Then each uses only its own tests and configurations, in three steps: choose, change, accept.

\paragraph{Choose.}
Each configuration has an estimated score and the variance of that estimate, both defined below. The agent chooses by Thompson sampling~\cite{thompson1933}: it draws one value for each candidate from a normal distribution with that mean and variance, and takes the highest. The draw is first among the best configurations of all the algorithms, which gives the algorithm, then among its configurations. Therefore, an algorithm competes through its best configuration only, however many it has. 

\paragraph{Change.}
One parameter of the configuration, drawn at random, is multiplied or divided, with equal chance, by $2^{r}$, with $r$ uniform in $[0,1)$, so a change is at most a factor of 2. Since it is relative to the value in the code, no parameter needs a range. In contrast, the configurator of LLaMEA-HPO needs the domain of each, which the model writes~\cite{vanstein2026}. The parameters are the numerical constants of the program, found in its syntax tree, but not 0, the integer 1, small tolerances, indices or the axis of an array operation (Section~S5.3). Each algorithm has its own, as many as the model wrote, because algorithms are compared only by their scores.

\paragraph{Accept.}
The new configuration and its parent are compared by one test each, on the same instance. The new one is accepted if it scores higher, and otherwise, or if it fails, it is discarded. The instance is one on which the parent has already been compared or a new one: with $n$ such instances, each has probability $1/(n+1)$, and so does a new one. While old instances save tests, new ones guard against fitting to a few. For example, in the algorithm that was returned, one agent changed the 0.4 of \texttt{improvement\_rate > 0.4} and kept the change, because the score of the test rose. Figure~\ref{fig:overview}d draws that change and a later one, which was discarded. After many moves the constant ends at a rate that is never reached: the swarm has switched off a rule that the model wrote.  It changed some condition in 19 of our 20 final algorithms (Section~S4.5).

\paragraph{The estimate.}
The estimate of an initial configuration is the mean of its tests. The variance of one test is that of the scores of a configuration over instances, pooled over the configurations with more than one test. An accepted configuration starts from the estimate of its parent plus the gain it showed, and the variance of one test is added to that of the parent. However, that gain is optimistic, because a move is accepted only when its gain is positive. Later tests correct it, and the final comparison ranks by its own tests.

\subsection{Together: Join}
\label{sec:together}
The agents stop working apart when every answer of the model has come and has been tested, repaired or discarded. They join then, and not at a fixed time, because that time would be one more parameter, and none of the four times that we compared gave a higher score. The algorithm to work on is then selected.

The best configuration of each algorithm, by the tests of all the agents, enters a sequential halving~\cite{karnin2013}: all are tested on one instance, the better half is kept, the number of instances doubles, and so on until one is left. Its algorithm, $a^{*}$, is the one that all the agents work on from then on.

Each agent then puts its best configuration of $a^{*}$ in a common record, next to the initial one. There each starts again with the score of one test, on the same instance for all, so that those of different agents can be compared. The agents interact through this record, a form of stigmergy: from here on each uses all the tests and configurations in it, and what one finds, others can build on.

Two moves that combine configurations take the place of Change, and each is tried first with equal chance. In a \emph{crossover}, the configuration takes from another one, also chosen by Thompson sampling, the parameter values of $m$ of the $D$ components in which they differ, with $m$ uniform from 1 to $D$. For example, one crossover on the algorithm returned took \texttt{mutation}, \texttt{adapt} and \texttt{local\_search} from the other configuration and kept its own \texttt{run}.

In a \emph{difference move}, two other configurations are drawn at random. If $\theta^{+}$ is the one with the higher estimate and $\theta^{-}$ the other, every parameter $k$ of the parent is multiplied by $(\theta^{+}_k/\theta^{-}_k)^{r}$, with one $r$ for the whole move, uniform in $[0,1)$. On a logarithmic scale this is the step of heuristic crossover~\cite{wright1991,herrera1998}, which goes from the worse towards the better with a random length. However, as in differential evolution~\cite{storn1997}, the step is added to a third configuration. The parent is chosen and the move accepted as before. In Figure~\ref{fig:overview}e, 18 agents made the moves that led to the algorithm returned.

\subsection{The final comparison: Compare}
\label{sec:final}
When the time of the search ends, the configuration with the highest estimate owes part of that height to luck, so it is not returned directly. Instead, a second sequential halving compares three groups: (1)~the best configuration of each algorithm; (2)~as many others with the highest estimates, in case the first ones are ahead by luck; and (3)~from the common record, up to as many as in (1) and (2) together, so that the work of the agents together is compared too. They are ranked by the mean of their tests in this comparison, where a failed test counts as 0, and the one left is the result of the run. For example, the configuration that led on the first instance had a much lower mean on the first eight, and it was left out there. This comparison uses the instances of the one that selected $a^{*}$, in the same order. Three disjoint sets of instances guide the search, select the algorithm and give the scores that we report. The final comparison comes after $T$ and has no time limit.

In our experiments $B$ is 100 calls, $T$ is 39 minutes and $N$ is 72, except where we vary it. Those reported here ran on the supercomputer MareNostrum 5. SwarmRefine itself has two parameters that we compared with other values, and Table~\ref{tab:inputs} gives the reason for each value. Section~S2 gives every rule as a formula, Section~S5 gives the setting of the experiments, and  the code is at \url{https://github.com/camilochs/swarmrefine}, with the recorded answers of the model.

\begin{table}[t]
\caption{The two parameters of SwarmRefine. \normalfont They keep these values in every experiment except their own comparison. Each was compared with the values named, changed alone, first on 16 of the 20 recordings of Section~\ref{sec:one-piece}.}
\label{tab:inputs}
\footnotesize
\renewcommand{\arraystretch}{1.15}
\begin{tabular}{@{}>{\raggedright\arraybackslash}p{0.19\linewidth}>{\raggedright\arraybackslash}p{0.07\linewidth}>{\raggedright\arraybackslash}p{0.66\linewidth}@{}}
\toprule
 & Value & Why this value \\
\midrule
Share of the time left in which the calls are spent & 1/2 & With every call at the start the score is significantly lower (Section~\ref{sec:swarm-size}; both measurements in Table~S19). \\
Largest factor of a change & 2 & The simpler of the two laws that we compared. With factors from 1.19 to 4, small ones more likely, the test does not show a difference (Table~S17). \\
\bottomrule
\end{tabular}
\end{table}

\section{Results}
\label{sec:results}

\paragraph{The systems.}
SwarmRefine, LLaMEA~\cite{vanstein2025} and LLaMEA-HPO~\cite{vanstein2026} use Qwen3-Coder-Next, with the same sampling values and list of modules, and have the same number of calls a run, the budget of LLaMEA's paper. LLaMEA's code runs unchanged, in its paper's (1+1) form but with its default request. LLaMEA-HPO uses the same loop and tunes each new algorithm with SMAC, so its row in Table~\ref{tab:results} compares SwarmRefine with the loop and SMAC, a standard configurator, together. We adapted its authors' published example, which does not run with this version of LLaMEA, with its prompts and SMAC settings, in the (1+1) form of their paper. It makes fewer independent runs, as each one lasts many hours. Table~S20 lists what else differs between them.

\paragraph{Scoring and tests.}
Both sides of a comparison are scored by the same program on the same 25 instances of each function, which no run used. We test six differences in 5 dimensions with permutation tests over the runs, and also with Welch's where they are not paired, at 0.05 with Holm's correction. Table~S18 gives all the tests, and Table~S19 the intervals of the main differences.

\paragraph{Recordings.}
Since the answers of the model change from run to run, we record them: a \emph{recording} keeps the answers of one run, with the minute at which each arrives. SwarmRefine can then run again on the same answers, with a piece or without it, so a difference does not come from the model.

\subsection{Same swarm, two sources of algorithms}
\label{sec:sources}
\begin{figure}
\includegraphics{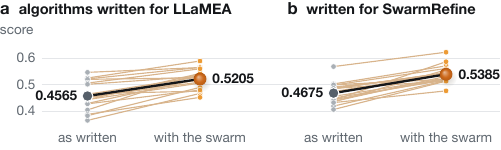}
\caption{Two sources of algorithms, with the swarm and without it. \normalfont Each line is a run, with the same 100 algorithms at both ends: as written, selected by the final comparison, and refined by 72 agents on recorded answers, so our mean is not that of Table~\ref{tab:results}.}
\label{fig:sources}
\end{figure}

SwarmRefine gets its algorithms from its own calls. We measure what the swarm adds to them and, separately, to LLaMEA's.

\paragraph{What the swarm adds.}
SwarmRefine scores higher than the model alone in each of the 20 runs, by 17\,\% on average, a significant difference. To see how much comes from the swarm, we take the same answers of each run of SwarmRefine and leave the agents' work out, which gives the model alone: nothing is repaired, changed or combined, and the algorithms that run go to the same final comparison as the model wrote them. This is the random search baseline of the LLaMEA paper~\cite{vanstein2025}, with our request and final comparison. LLaMEA's authors place EoH between LLaMEA and random search~\cite{vanstein2025}.

\paragraph{Refining LLaMEA's algorithms.}
The swarm receives the algorithms of each of LLaMEA's 20 runs, with no further call and in about the processor hours of one of ours. It improves every run, as Figure~\ref{fig:sources}a shows. The returned algorithm scores 16\,\% higher on average than LLaMEA's final one, and almost as much if that one has our restart and bounds (Section~\ref{sec:test}). Both differences are significant, and little comes from the final comparison alone (Table~S27).

The swarm raises LLaMEA's algorithms, written with feedback, about as much as ours, and with it they score higher than ours without it: Figure~\ref{fig:sources} gives the four means. Therefore, most of the difference with LLaMEA in Section~\ref{sec:live} comes from refining.

\subsection{Same calls, three systems}
\label{sec:live}
Here SwarmRefine with 72 agents, LLaMEA and LLaMEA-HPO work with live calls, and we ask which one returns the best final algorithm for the same number of calls. Table~\ref{tab:results} also gives the model alone and the tuned CMA-ES of LLaMEA's paper.

\begin{table}[t]
\caption{Score of the algorithm that each system returns, in 5 dimensions. \normalfont Means of 20 runs, 10 for LLaMEA-HPO; $\pm$ is half the width of the 95\,\% interval. A dash: not measured. In bold, the highest score of the systems that design. After 10 and 50 calls, the algorithm that the system would return then, for SwarmRefine without Join. Hours: processor hours of a run, with the final comparison and without the model server; $\leq$ counts waiting cores. Combined: on 100 combinations of the functions. $^{*}$On the same answers of the model as the first row, without new calls.}
\label{tab:results}
\footnotesize
\setlength{\tabcolsep}{4pt}
\begin{tabular}{@{}lccccc@{}}
\toprule
& \shortstack{10\\calls} & \shortstack{50\\calls} & \shortstack{Final\\score} & Combined & Hours \\
\midrule
SwarmRefine, 72 agents & 0.3908 & 0.4962 & \textbf{0.5466}$\pm$.011 & \textbf{0.7654} & $\leq 51.9$ \\
SwarmRefine, 5 agents$^{*}$ & --- & --- & 0.5124$\pm$.017 & 0.7436 & $\leq 5.7$ \\
SwarmRefine, 3 agents$^{*}$ & --- & --- & 0.5031$\pm$.017 & 0.7397 & $\leq 4.0$ \\
LLaMEA-HPO & 0.3340 & 0.4522 & 0.4682$\pm$.029 & 0.6713 & 61.9 \\
LLaMEA & 0.3201 & 0.4092 & 0.4491$\pm$.022 & 0.6723 & 3.6 \\
Model alone$^{*}$ & 0.3267 & 0.4295 & 0.4675$\pm$.017 & 0.7124 & 2.0 \\
\midrule
Tuned CMA-ES & --- & --- & 0.6483 & 0.8595 & --- \\
\bottomrule
\end{tabular}
\end{table}

\begin{figure}[t]
\includegraphics{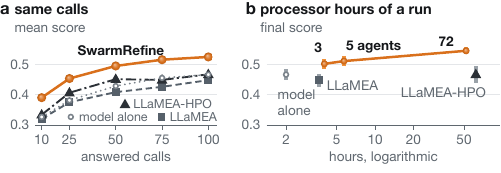}
\caption{The score of each system, by calls and by processor hours. \normalfont Means of 20 runs, 10 for LLaMEA-HPO. (a)~The algorithm that each system would return after each count of calls; for SwarmRefine, without Join. (b)~The final score and its 95\,\% interval, by the hours of Table~\ref{tab:results}. LLaMEA-HPO's median is 37.3 hours.}
\label{fig:cost}
\end{figure}

\paragraph{The final algorithms.}
In 5 dimensions SwarmRefine scores 22\,\% higher than LLaMEA and 17\,\% higher than LLaMEA-HPO (Table~\ref{tab:results}), and both differences are significant. With our restart and bounds, LLaMEA's algorithms still score significantly lower (Table~S19). SwarmRefine is above both on 21 of the 24 functions, and slightly below LLaMEA on the other three (Table~S34). The gain over LLaMEA is largest on the ill-conditioned functions, $f_{10}$--$f_{14}$. On $f_1$--$f_5$ and $f_{20}$--$f_{24}$ SwarmRefine has about the same mean as the tuned CMA-ES, although the latter is higher over all the functions.

With 50 calls SwarmRefine already has a higher mean score than LLaMEA and LLaMEA-HPO with 100. With 100 each, it uses 44\,\% fewer tokens than LLaMEA, as its requests carry no algorithm. At the five counts of Figure~\ref{fig:cost}a its mean is the highest (Table~S13).

We also scored the final algorithms, in 5 dimensions, on 100 combinations of the BBOB functions~\cite{vermetten2025}, taken from those stored in LLaMEA's repository, which no run of these systems had used. In Table~\ref{tab:results}, SwarmRefine again scores significantly higher than LLaMEA, LLaMEA-HPO and the model alone (Tables~S19 and~S33).

\paragraph{With only 3 agents.}
With 3 agents, its smallest number, SwarmRefine scores 12\,\% higher than LLaMEA in about the same processor hours, and with 5, 14\,\% higher (Table~\ref{tab:results}); both differences are significant. In contrast, LLaMEA-HPO, which refines inside the loop with SMAC, takes many more processor hours than SwarmRefine with 5 agents, and its mean score is lower, as Figure~\ref{fig:cost}b draws. Every call sends the same text, so what the model writes does not depend on the number of agents. Therefore, the runs with 3 and 5 take the same recorded answers as those with 72, each tested and, if needed, repaired by one agent, and their hours include that work (Section~S6.5). Table~S23 compares, at equal processor hours, one run with 72 agents with several runs of the other systems.

\paragraph{In 10 and 20 dimensions.}
The swarm can also refine in 20 dimensions, as Table~\ref{tab:dimensions} shows. With the same answers and minutes, the score there is more than double that of refining in 5, and higher in every run. Most of the gain comes from $f_1$--$f_5$, and the mean of the other 19 also rises. Therefore, the swarm can refine the same algorithms again for 20 dimensions, with no further call. We also scored in 10 and 20 the final algorithms of 72 agents and of LLaMEA, designed in 5. In 10, SwarmRefine scores significantly higher. In 20 no difference is shown.

\begin{table}[t]
\caption{Scores in 10 and 20 dimensions. \normalfont Means of 20 runs. Refined in: the dimension of the tests in which the algorithms were designed. Last two rows: on the same recorded answers and on instances of their own. In bold, the higher, where the test shows it.}
\label{tab:dimensions}
\footnotesize
\begin{tabular}{@{}lccc@{}}
\toprule
 & Refined in & Scored in & Score \\
\midrule
SwarmRefine & 5\,D & 10\,D & \textbf{0.2333} \\
LLaMEA & 5\,D & 10\,D & 0.2076 \\
\midrule
SwarmRefine & 5\,D & 20\,D & 0.0921 \\
LLaMEA & 5\,D & 20\,D & 0.0978 \\
\midrule
SwarmRefine, recorded answers & 20\,D & 20\,D & \textbf{0.2007} \\
SwarmRefine, recorded answers & 5\,D & 20\,D & 0.0876 \\
\bottomrule
\end{tabular}
\end{table}

\subsection{Same answers, one piece less}
\label{sec:one-piece}
\begin{figure}
\includegraphics{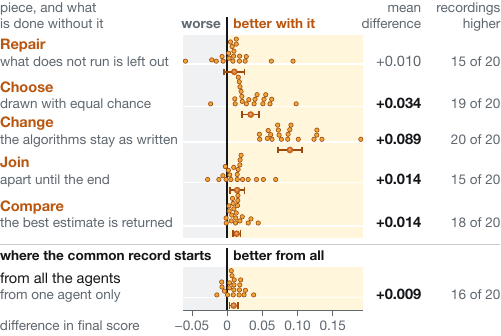}
\caption{The final score with each piece minus the score without it. \normalfont Each point is a recording, with the same answers on both sides. The sphere is the mean and the line its 95\,\% interval. In bold, what the tests show. Below, a control of Join, tested at 0.01.}
\label{fig:pieces}
\end{figure}

The mean score is higher with each piece. We take out, one at a time, the pieces that carry out the principles of Section~\ref{sec:principles}, all but \emph{Write}, without which there is no algorithm. There are 20 recordings, of other runs than those of Section~\ref{sec:live}. Figure~\ref{fig:pieces} shows the difference in every recording, and for Choose, Change, Join and Compare it passes a two-sided permutation test at 0.05, with Holm's correction over the five pieces. Four rules of the design were chosen on the first 16 of these recordings, on other instances. In the other four, which we separated after the results, the score is always higher with each piece (Table~S11).

\paragraph{Change.}
The largest difference is that of Change, and the final score is higher with it in the 20 recordings: the configurations that the model writes can be improved without another call. Without Change, however, Choose and Join have no new configurations to work on. Therefore, in this comparison both sides run without Join, and the difference measures the whole search of the agents while apart. The side without Change is not the model alone, as the repaired algorithms also compete there.

\paragraph{Choose and Compare.}
With Choose the score is higher in 19 of the 20 recordings. Without it, an agent draws an algorithm, and then one of its configurations, with equal chance. With Compare the score is higher in 18 of the 20. Without it, SwarmRefine returns the configuration with the best estimate of the search.

\paragraph{Join.}
The score is higher with Join in 15 of the 20 recordings. The side without it is a swarm whose agents never share the configurations that they find, with the same answers, agents and minutes of search. Those agents test 7\,\% more changes, so the gain does not come from testing more (Section~S4.1). When the common record starts  with the configurations of only the agent with the highest estimate, the score is significantly lower (last row of Figure~\ref{fig:pieces}), so part of that gain comes from pooling what all of them found.

\paragraph{Repair.}
Repair is different, since its aim is to give the swarm more algorithms to work on, and it gives 27\,\% more. In the runs with the model (Section~\ref{sec:live}), it recovers about a third of the answers that fail their first test. In the recordings, where a stricter rule left more answers to repair, the mean score is also higher with it, although the permutation test does not show this difference.

These differences cannot be added up, since each piece works on what the others leave. Still, most of the gain comes from the search apart (Table~S15), and with 72 agents working together adds to it significantly.

\subsection{Same answers, more agents}
\label{sec:swarm-size}
\begin{figure}
\includegraphics{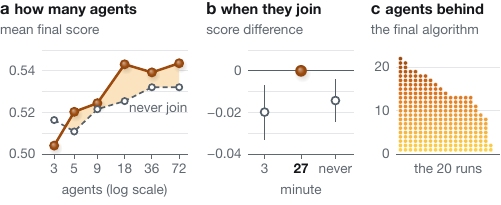}
\caption{How many agents, when they join, and who refined the result. \normalfont (a)~Means of the 20 recordings. The band is what joining adds from 5 agents on. Scored on other instances than Figure~\ref{fig:pieces}. (b)~Paired difference with 72 agents and its 95\,\% interval, each on its own 20 recordings. (c)~The 20 runs with the model: a ball is an agent whose moves in the common record led to the final algorithm.}
\label{fig:swarm}
\end{figure}

The mean final score rises with the number of agents. Figure~\ref{fig:swarm}a gives it for 3 to 72 agents on the 20 recordings, with and without Join. Each agent brings a core, so a larger swarm makes more tests. With Join, the trend is positive in every recording, and significant. That rise comes between 3 and 18 agents, and from there on the means are close. With more agents a good score also comes sooner. The mean is higher with Join from 5 agents on, and lower with 3, whose selection of $a^*$ often does not end in time. Moreover, 18 and 36 agents with Join have higher means than 72 without it (Table~S10).

When the agents join matters too. In Figure~\ref{fig:swarm}b, the score is significantly lower if the 72 never join, or if all calls are made at the start and they join almost at once. The latter changes both when the answers come and when the agents join. In island models, too frequent migrations lose diversity and rare ones degrade the performance~\cite{skolicki2005}, and one function needs both phases~\cite{lassig2010}.

In 19 of the 20 runs of Section~\ref{sec:live}, a median of 14 agents refined the final algorithm together, as Figure~\ref{fig:swarm}c and Section~S4.4 show.

\section{Discussion}
\label{sec:discussion}

This work began with one question: should the language model that writes an algorithm also refine it? Suppose that a capable model returns, for a well-known optimization problem, a sophisticated algorithm built from heuristics that have stood the test of time. Do we still need the model to refine it? Not necessarily. Many of those heuristics may be hard to replace with something new, and the algorithm may only need small adjustments, for example in the values of its parameters or in the rules of its search. Such surgical changes keep the structure, and much simpler processes can make them: the agents of this paper. SwarmRefine is based on that separation of responsibilities. This is not a case against frameworks that iterate with the model. Our results show that the swarm can improve the algorithms the model writes without asking it to revise them. What, then, would the swarm’s tests have to show to justify another call to the model?

This division of labour does more than save calls.

\paragraph{What the model is for.}
In all these runs SwarmRefine calls the model for one thing only. A tutorial on language models as variation operators starts from the null option: add a model only when it supplies a capability that classical operators, hyper-heuristics or configuration methods cannot effectively provide~\cite{chaconsartori2026operators}. Here that capability is to write a complete algorithm from a task described in words. The refining, which keeps the structure, repairs aside, can be decoupled from it: with no further call, the swarm raises the score of its own algorithms and of LLaMEA's. What we claim is that this refining does not need the model, and not that our agents do it better than a configurator. A call may still pay off once the agents stop finding improvements, provided that the swarm as a whole justifies it, as Section~\ref{sec:conclusion} proposes.

\paragraph{Error as a condition of the design.} Of the 2,000 answers of the model, 914 did not pass their first test. Such errors come from the stochastic architecture of a language model~\cite{chaconsartori2026architectures}, so we take error not as an accident that a better request removes but as the condition under which the system has to work. Answers that do not run are easy to find, and Repair recovers some. The other kind of error looks like a success: a lucky configuration runs, scores high and can be the one returned. It is only found by a test that did not take part in producing it, and comparing again, on instances that no agent used, raises the final score.

\paragraph{The weight of the system.} How large must the model be? \texttt{irace-evo} chose an efficient, low-cost model on purpose, and found heuristics that surpassed the one it started from~\cite{chaconsartori2025iraceevo}. We follow the same criterion. In six recordings of each of the two models that we ran, with about half the answers of a run, the swarm always raises the score: by 25\,\% on average with Qwen3-Coder-Next and by 6\,\% with the larger Kimi K2.5, whose algorithms start higher (Section~S6.11). A loop, in contrast, may suit one model and not the next. The (1+1) form of LLaMEA scores above random search with GPT-4, but below its (1,1) form with GPT-4o~\cite{vanstein2025}, and with the open model used here it is not told apart from the model alone (Figure~\ref{fig:cost}a). A possible reason is a lack of variety: two of its algorithms in a run share 27\,\% of their lines, against 6\,\% for the model alone (Section~S6.10). A later study by authors of LLaMEA points the same way: the better of its two (1+1) variants, which we did not run, also asks for an algorithm different from those before~\cite{vanstein2026behaviour}.

\paragraph{Whose machine it runs on.} In 2024 most such systems had been evaluated only with closed models~\cite{zhang2024importance}. Open models are not toys. They have already been enough to discover algorithms~\cite{assumpcao2026codeevolve}, and here a model that we ran ourselves wrote all our algorithms, with the scores of Table~\ref{tab:results}. Moreover, a closed model cannot guarantee full privacy, because an external provider receives the problem and the algorithms. That provider also charges for every call, and can change or withdraw the model.

\paragraph{What is left to the designer.} Nobody here writes the algorithm by hand or sets its parameters. The judgement, however, has to be one's own: the designer decides what counts as a good algorithm---the functions, the budget, the score---and which tests have the last word. Automating the design therefore gives the designer more responsibility: to make sure that the tests reward what is wanted.

\section{Limits}
\label{sec:limits}
All the algorithms were written for the BBOB functions, in 5 dimensions, and the 100 combinations come from them. The comparison with LLaMEA and LLaMEA-HPO uses one model, at equal calls, so its conclusions are for that model. Finally, the agents join only when every answer has come and been tested, so with a very slow model they would not join.

\section{Conclusion}
\label{sec:conclusion}
In this work, we presented SwarmRefine: a language model writes optimization algorithms, and a swarm of agents refines them with no further call. On BBOB in 5 dimensions, with the same model and number of calls, its final algorithms score 22\,\% higher than LLaMEA's, and higher than LLaMEA-HPO's. With only 3 agents, in about LLaMEA's hours, they score higher than LLaMEA's. With the same answers, the swarm raises the score in all 20 runs, and in LLaMEA's 20. The mean rises with each piece, and up to 18 agents. With 72, SwarmRefine scores higher than LLaMEA in 10 dimensions, and than both on combinations of the functions. In 20 dimensions the difference between SwarmRefine and LLaMEA is not significant, but refining the same answers directly there more than doubles SwarmRefine’s score.

The next step is a swarm whose agents also change the code to improve it, since the rules that choose the tests and compare again do not depend on what a change consists of. These changes would be surgical: one part of the algorithm, and only where the swarm's own tests show that moving its parameters is no longer enough. A call to the model would then be the exception, limited to that part and justified by what the swarm has found.

\begin{acks}
The author thankfully acknowledges the computer resources at MareNostrum 5 and the technical support provided by Barcelona Supercomputing Center (RES-FI-2026-2-0084).
\end{acks}

\bibliographystyle{ACM-Reference-Format}

\section*{Declaration of generative AI and AI-assisted technologies in the manuscript preparation process}
During the preparation of this work the author used Claude (Anthropic) to write the code that runs and analyses the experiments and draws the figures, and to polish the prose. After using this tool, the author reviewed and edited the content as needed and takes full responsibility for the content of the published article.

\bibliography{references}


\begin{thebibliography}{36}

%%% the Web address.

\ifx \showCODEN    \undefined \def \showCODEN     #1{\unskip}     \fi
\ifx \showISBNx    \undefined \def \showISBNx     #1{\unskip}     \fi
\ifx \showISBNxiii \undefined \def \showISBNxiii  #1{\unskip}     \fi
\ifx \showISSN     \undefined \def \showISSN      #1{\unskip}     \fi
\ifx \showLCCN     \undefined \def \showLCCN      #1{\unskip}     \fi
\ifx \shownote     \undefined \def \shownote      #1{#1}          \fi
\ifx \showarticletitle \undefined \def \showarticletitle #1{#1}   \fi
\ifx \showURL      \undefined \def \showURL       {\relax}        \fi
% invisible to TeX
\providecommand\bibfield[2]{#2}
\providecommand\bibinfo[2]{#2}
\providecommand\natexlab[1]{#1}
\providecommand\showeprint[2][]{arXiv:#2}

\bibitem[Affenzeller et~al\mbox{.}(2009)]%
        {affenzeller2009}
\bibfield{author}{\bibinfo{person}{Michael Affenzeller},
  \bibinfo{person}{Stephan Winkler}, \bibinfo{person}{Stefan Wagner}, {and}
  \bibinfo{person}{Andreas Beham}.} \bibinfo{year}{2009}\natexlab{}.
\newblock \bibinfo{booktitle}{\emph{{Genetic Algorithms and Genetic
  Programming: Modern Concepts and Practical Applications}}}.
\newblock \bibinfo{publisher}{Chapman and Hall/CRC}.
\newblock
\href{https://doi.org/10.1201/9781420011326}{doi:\nolinkurl{10.1201/9781420011326}}


\bibitem[Assump{\c{c}}{\~a}o et~al\mbox{.}(2026)]%
        {assumpcao2026codeevolve}
\bibfield{author}{\bibinfo{person}{Henrique Assump{\c{c}}{\~a}o},
  \bibinfo{person}{Diego Leonardo~Braga Ferreira},
  \bibinfo{person}{Leandro~Augusto Lacerda~Campos}, {and}
  \bibinfo{person}{Fabricio Murai}.} \bibinfo{year}{2026}\natexlab{}.
\newblock \showarticletitle{{CodeEvolve}: an open-source evolutionary framework
  for algorithmic discovery and optimization}. In
  \bibinfo{booktitle}{\emph{Findings of the Association for Computational
  Linguistics: EMNLP 2026}}. \bibinfo{publisher}{Association for Computational
  Linguistics}, \bibinfo{pages}{28559--28581}.
\newblock
\href{https://doi.org/10.18653/2026.findings-emnlp.1345}{doi:\nolinkurl{10.18653/2026.findings-emnlp.1345}}


\bibitem[Bezerra et~al\mbox{.}(2016)]%
        {bezerra2016}
\bibfield{author}{\bibinfo{person}{Leonardo C.~T. Bezerra},
  \bibinfo{person}{Manuel L{\'o}pez-Ib{\'a}{\~n}ez}, {and}
  \bibinfo{person}{Thomas St{\"u}tzle}.} \bibinfo{year}{2016}\natexlab{}.
\newblock \showarticletitle{{Automatic Component-Wise Design of Multiobjective
  Evolutionary Algorithms}}.
\newblock \bibinfo{journal}{\emph{IEEE Transactions on Evolutionary
  Computation}} \bibinfo{volume}{20}, \bibinfo{number}{3}
  (\bibinfo{year}{2016}), \bibinfo{pages}{403--417}.
\newblock
\href{https://doi.org/10.1109/tevc.2015.2474158}{doi:\nolinkurl{10.1109/tevc.2015.2474158}}


\bibitem[Burke et~al\mbox{.}(2013)]%
        {burke2013}
\bibfield{author}{\bibinfo{person}{Edmund~K. Burke}, \bibinfo{person}{Michel
  Gendreau}, \bibinfo{person}{Matthew Hyde}, \bibinfo{person}{Graham Kendall},
  \bibinfo{person}{Gabriela Ochoa}, \bibinfo{person}{Ender {\"O}zcan}, {and}
  \bibinfo{person}{Rong Qu}.} \bibinfo{year}{2013}\natexlab{}.
\newblock \showarticletitle{{Hyper-heuristics: a survey of the state of the
  art}}.
\newblock \bibinfo{journal}{\emph{Journal of the Operational Research Society}}
  \bibinfo{volume}{64}, \bibinfo{number}{12} (\bibinfo{year}{2013}),
  \bibinfo{pages}{1695--1724}.
\newblock
\href{https://doi.org/10.1057/jors.2013.71}{doi:\nolinkurl{10.1057/jors.2013.71}}


\bibitem[Chac{\'o}n~Sartori(2026)]%
        {chaconsartori2026architectures}
\bibfield{author}{\bibinfo{person}{Camilo Chac{\'o}n~Sartori}.}
  \bibinfo{year}{2026}\natexlab{}.
\newblock \showarticletitle{{Architectures of Error: A Philosophical Inquiry
  into Human and AI Code}}.
\newblock \bibinfo{journal}{\emph{Philosophy \& Technology}}
  \bibinfo{volume}{39}, \bibinfo{number}{1}, Article \bibinfo{articleno}{55}
  (\bibinfo{year}{2026}), \bibinfo{numpages}{30}~pages.
\newblock
\href{https://doi.org/10.1007/s13347-026-01056-x}{doi:\nolinkurl{10.1007/s13347-026-01056-x}}


\bibitem[Chac{\'o}n~Sartori and Blum(2025)]%
        {chaconsartori2025iraceevo}
\bibfield{author}{\bibinfo{person}{Camilo Chac{\'o}n~Sartori} {and}
  \bibinfo{person}{Christian Blum}.} \bibinfo{year}{2025}\natexlab{}.
\newblock \bibinfo{title}{{irace-evo: Automatic Algorithm Configuration
  Extended With LLM-Based Code Evolution}}.
\newblock
\showeprint[arxiv]{2511.14794}
\urldef\tempurl%
\url{https://arxiv.org/abs/2511.14794}
\showURL{%
\tempurl}


\bibitem[Chac{\'o}n~Sartori et~al\mbox{.}(2025)]%
        {chaconsartori2025joinforces}
\bibfield{author}{\bibinfo{person}{Camilo Chac{\'o}n~Sartori},
  \bibinfo{person}{Christian Blum}, \bibinfo{person}{Filippo Bistaffa}, {and}
  \bibinfo{person}{Guillem Rodr{\'i}guez~Corominas}.}
  \bibinfo{year}{2025}\natexlab{}.
\newblock \showarticletitle{{Metaheuristics and Large Language Models Join
  Forces: Toward an Integrated Optimization Approach}}.
\newblock \bibinfo{journal}{\emph{IEEE Access}}  \bibinfo{volume}{13}
  (\bibinfo{year}{2025}), \bibinfo{pages}{2058--2079}.
\newblock
\href{https://doi.org/10.1109/access.2024.3524176}{doi:\nolinkurl{10.1109/access.2024.3524176}}


\bibitem[Chac{\'o}n~Sartori et~al\mbox{.}(2026)]%
        {chaconsartori2026operators}
\bibfield{author}{\bibinfo{person}{Camilo Chac{\'o}n~Sartori},
  \bibinfo{person}{Guillem Rodr{\'i}guez-Corominas}, {and}
  \bibinfo{person}{Christian Blum}.} \bibinfo{year}{2026}\natexlab{}.
\newblock \bibinfo{title}{{From Hand-Crafted to LLM-Based Variation Operators
  in Metaheuristics: A Tutorial}}.
\newblock
\showeprint[arxiv]{2609.31649}
\urldef\tempurl%
\url{https://arxiv.org/abs/2609.31649}
\showURL{%
\tempurl}


\bibitem[de~Nobel et~al\mbox{.}(2024)]%
        {denobel2024ioh}
\bibfield{author}{\bibinfo{person}{Jacob de Nobel}, \bibinfo{person}{Furong
  Ye}, \bibinfo{person}{Diederick Vermetten}, \bibinfo{person}{Hao Wang},
  \bibinfo{person}{Carola Doerr}, {and} \bibinfo{person}{Thomas B{\"a}ck}.}
  \bibinfo{year}{2024}\natexlab{}.
\newblock \showarticletitle{{IOHexperimenter}: Benchmarking Platform for
  Iterative Optimization Heuristics}.
\newblock \bibinfo{journal}{\emph{Evolutionary Computation}}
  \bibinfo{volume}{32}, \bibinfo{number}{3} (\bibinfo{year}{2024}),
  \bibinfo{pages}{205--210}.
\newblock
\href{https://doi.org/10.1162/evco_a_00342}{doi:\nolinkurl{10.1162/evco_a_00342}}


\bibitem[Fang et~al\mbox{.}(2026)]%
        {gao2026autoscientists}
\bibfield{author}{\bibinfo{person}{Ada Fang}, \bibinfo{person}{Shanghua Gao},
  {and} \bibinfo{person}{Marinka Zitnik}.} \bibinfo{year}{2026}\natexlab{}.
\newblock \showarticletitle{{AutoScientists: Self-Organizing Agent Teams for
  Long-Running Scientific Experimentation}}. In \bibinfo{booktitle}{\emph{The
  Fortieth Annual Conference on Neural Information Processing Systems}}.
\newblock
\urldef\tempurl%
\url{https://openreview.net/forum?id=YTZM5qShYw}
\showURL{%
\tempurl}


\bibitem[Garnier et~al\mbox{.}(2007)]%
        {garnier2007}
\bibfield{author}{\bibinfo{person}{Simon Garnier}, \bibinfo{person}{Jacques
  Gautrais}, {and} \bibinfo{person}{Guy Theraulaz}.}
  \bibinfo{year}{2007}\natexlab{}.
\newblock \showarticletitle{{The biological principles of swarm intelligence}}.
\newblock \bibinfo{journal}{\emph{Swarm Intelligence}} \bibinfo{volume}{1},
  \bibinfo{number}{1} (\bibinfo{year}{2007}), \bibinfo{pages}{3--31}.
\newblock
\href{https://doi.org/10.1007/s11721-007-0004-y}{doi:\nolinkurl{10.1007/s11721-007-0004-y}}


\bibitem[Hansen et~al\mbox{.}(2021)]%
        {hansen2021coco}
\bibfield{author}{\bibinfo{person}{Nikolaus Hansen}, \bibinfo{person}{Anne
  Auger}, \bibinfo{person}{Raymond Ros}, \bibinfo{person}{Olaf Mersmann},
  \bibinfo{person}{Tea Tu{\v{s}}ar}, {and} \bibinfo{person}{Dimo Brockhoff}.}
  \bibinfo{year}{2021}\natexlab{}.
\newblock \showarticletitle{{COCO}: a platform for comparing continuous
  optimizers in a black-box setting}.
\newblock \bibinfo{journal}{\emph{Optimization Methods and Software}}
  \bibinfo{volume}{36}, \bibinfo{number}{1} (\bibinfo{year}{2021}),
  \bibinfo{pages}{114--144}.
\newblock
\href{https://doi.org/10.1080/10556788.2020.1808977}{doi:\nolinkurl{10.1080/10556788.2020.1808977}}


\bibitem[Herrera et~al\mbox{.}(1998)]%
        {herrera1998}
\bibfield{author}{\bibinfo{person}{F. Herrera}, \bibinfo{person}{M. Lozano},
  {and} \bibinfo{person}{J.~L. Verdegay}.} \bibinfo{year}{1998}\natexlab{}.
\newblock \showarticletitle{{Tackling Real-Coded Genetic Algorithms: Operators
  and Tools for Behavioural Analysis}}.
\newblock \bibinfo{journal}{\emph{Artificial Intelligence Review}}
  \bibinfo{volume}{12}, \bibinfo{number}{4} (\bibinfo{year}{1998}),
  \bibinfo{pages}{265--319}.
\newblock
\href{https://doi.org/10.1023/a:1006504901164}{doi:\nolinkurl{10.1023/a:1006504901164}}


\bibitem[Huang et~al\mbox{.}(2026)]%
        {huang2026bag}
\bibfield{author}{\bibinfo{person}{Qi Huang}, \bibinfo{person}{Furong Ye},
  \bibinfo{person}{Ananta Shahane}, \bibinfo{person}{Thomas B{\"a}ck}, {and}
  \bibinfo{person}{Niki van Stein}.} \bibinfo{year}{2026}\natexlab{}.
\newblock \bibinfo{title}{From Heuristic Selection to Automated Algorithm
  Design: {LLMs} Benefit from Strong Priors}.
\newblock
\showeprint[arxiv]{2603.02792}
\href{https://doi.org/10.48550/arXiv.2603.02792}{doi:\nolinkurl{10.48550/arXiv.2603.02792}}


\bibitem[Hutter et~al\mbox{.}(2009)]%
        {hutter2009}
\bibfield{author}{\bibinfo{person}{Frank Hutter}, \bibinfo{person}{Holger~H.
  Hoos}, \bibinfo{person}{Kevin Leyton-Brown}, {and} \bibinfo{person}{Thomas
  St{\"u}tzle}.} \bibinfo{year}{2009}\natexlab{}.
\newblock \showarticletitle{{ParamILS: An Automatic Algorithm Configuration
  Framework}}.
\newblock \bibinfo{journal}{\emph{Journal of Artificial Intelligence Research}}
   \bibinfo{volume}{36} (\bibinfo{year}{2009}), \bibinfo{pages}{267--306}.
\newblock
\href{https://doi.org/10.1613/jair.2861}{doi:\nolinkurl{10.1613/jair.2861}}


\bibitem[Karnin et~al\mbox{.}(2013)]%
        {karnin2013}
\bibfield{author}{\bibinfo{person}{Zohar Karnin}, \bibinfo{person}{Tomer
  Koren}, {and} \bibinfo{person}{Oren Somekh}.}
  \bibinfo{year}{2013}\natexlab{}.
\newblock \showarticletitle{{Almost Optimal Exploration in Multi-Armed
  Bandits}}. In \bibinfo{booktitle}{\emph{Proceedings of the 30th International
  Conference on Machine Learning}} \emph{(\bibinfo{series}{Proceedings of
  Machine Learning Research}, Vol.~\bibinfo{volume}{28})}.
  \bibinfo{publisher}{PMLR}, \bibinfo{pages}{1238--1246}.
\newblock


\bibitem[L{\"a}ssig and Sudholt(2010)]%
        {lassig2010}
\bibfield{author}{\bibinfo{person}{J{\"o}rg L{\"a}ssig} {and}
  \bibinfo{person}{Dirk Sudholt}.} \bibinfo{year}{2010}\natexlab{}.
\newblock \showarticletitle{{The Benefit of Migration in Parallel Evolutionary
  Algorithms}}. In \bibinfo{booktitle}{\emph{Proceedings of the 12th Annual
  Conference on Genetic and Evolutionary Computation}}.
  \bibinfo{publisher}{ACM}, \bibinfo{pages}{1105--1112}.
\newblock
\href{https://doi.org/10.1145/1830483.1830687}{doi:\nolinkurl{10.1145/1830483.1830687}}


\bibitem[Le~Goues et~al\mbox{.}(2012)]%
        {legoues2012}
\bibfield{author}{\bibinfo{person}{Claire Le~Goues}, \bibinfo{person}{ThanhVu
  Nguyen}, \bibinfo{person}{Stephanie Forrest}, {and} \bibinfo{person}{Westley
  Weimer}.} \bibinfo{year}{2012}\natexlab{}.
\newblock \showarticletitle{{GenProg: A Generic Method for Automatic Software
  Repair}}.
\newblock \bibinfo{journal}{\emph{IEEE Transactions on Software Engineering}}
  \bibinfo{volume}{38}, \bibinfo{number}{1} (\bibinfo{year}{2012}),
  \bibinfo{pages}{54--72}.
\newblock
\href{https://doi.org/10.1109/tse.2011.104}{doi:\nolinkurl{10.1109/tse.2011.104}}


\bibitem[Liu et~al\mbox{.}(2024)]%
        {liu2024eoh}
\bibfield{author}{\bibinfo{person}{Fei Liu}, \bibinfo{person}{Xialiang Tong},
  \bibinfo{person}{Mingxuan Yuan}, \bibinfo{person}{Xi Lin},
  \bibinfo{person}{Fu Luo}, \bibinfo{person}{Zhenkun Wang},
  \bibinfo{person}{Zhichao Lu}, {and} \bibinfo{person}{Qingfu Zhang}.}
  \bibinfo{year}{2024}\natexlab{}.
\newblock \showarticletitle{{Evolution of Heuristics: Towards Efficient
  Automatic Algorithm Design Using Large Language Model}}. In
  \bibinfo{booktitle}{\emph{Proceedings of the 41st International Conference on
  Machine Learning}} \emph{(\bibinfo{series}{Proceedings of Machine Learning
  Research}, Vol.~\bibinfo{volume}{235})}. \bibinfo{publisher}{PMLR},
  \bibinfo{pages}{32201--32223}.
\newblock


\bibitem[L{\'o}pez-Ib{\'a}{\~n}ez et~al\mbox{.}(2016)]%
        {lopezibanez2016}
\bibfield{author}{\bibinfo{person}{Manuel L{\'o}pez-Ib{\'a}{\~n}ez},
  \bibinfo{person}{J{\'e}r{\'e}mie Dubois-Lacoste}, \bibinfo{person}{Leslie
  P{\'e}rez~C{\'a}ceres}, \bibinfo{person}{Mauro Birattari}, {and}
  \bibinfo{person}{Thomas St{\"u}tzle}.} \bibinfo{year}{2016}\natexlab{}.
\newblock \showarticletitle{{The irace package: Iterated racing for automatic
  algorithm configuration}}.
\newblock \bibinfo{journal}{\emph{Operations Research Perspectives}}
  \bibinfo{volume}{3} (\bibinfo{year}{2016}), \bibinfo{pages}{43--58}.
\newblock
\href{https://doi.org/10.1016/j.orp.2016.09.002}{doi:\nolinkurl{10.1016/j.orp.2016.09.002}}


\bibitem[Qi et~al\mbox{.}(2015)]%
        {qi2015}
\bibfield{author}{\bibinfo{person}{Zichao Qi}, \bibinfo{person}{Fan Long},
  \bibinfo{person}{Sara Achour}, {and} \bibinfo{person}{Martin Rinard}.}
  \bibinfo{year}{2015}\natexlab{}.
\newblock \showarticletitle{{An analysis of patch plausibility and correctness
  for generate-and-validate patch generation systems}}. In
  \bibinfo{booktitle}{\emph{Proceedings of the 2015 International Symposium on
  Software Testing and Analysis}}. \bibinfo{publisher}{ACM},
  \bibinfo{pages}{24--36}.
\newblock
\href{https://doi.org/10.1145/2771783.2771791}{doi:\nolinkurl{10.1145/2771783.2771791}}


\bibitem[Romera-Paredes et~al\mbox{.}(2024)]%
        {romeraparedes2024funsearch}
\bibfield{author}{\bibinfo{person}{Bernardino Romera-Paredes},
  \bibinfo{person}{Mohammadamin Barekatain}, \bibinfo{person}{Alexander
  Novikov}, \bibinfo{person}{Matej Balog}, \bibinfo{person}{M.~Pawan Kumar},
  \bibinfo{person}{Emilien Dupont}, \bibinfo{person}{Francisco J.~R. Ruiz},
  \bibinfo{person}{Jordan~S. Ellenberg}, \bibinfo{person}{Pengming Wang},
  \bibinfo{person}{Omar Fawzi}, \bibinfo{person}{Pushmeet Kohli}, {and}
  \bibinfo{person}{Alhussein Fawzi}.} \bibinfo{year}{2024}\natexlab{}.
\newblock \showarticletitle{{Mathematical discoveries from program search with
  large language models}}.
\newblock \bibinfo{journal}{\emph{Nature}} \bibinfo{volume}{625},
  \bibinfo{number}{7995} (\bibinfo{year}{2024}), \bibinfo{pages}{468--475}.
\newblock
\href{https://doi.org/10.1038/s41586-023-06924-6}{doi:\nolinkurl{10.1038/s41586-023-06924-6}}


\bibitem[Skolicki and De~Jong(2005)]%
        {skolicki2005}
\bibfield{author}{\bibinfo{person}{Zbigniew Skolicki} {and}
  \bibinfo{person}{Kenneth De~Jong}.} \bibinfo{year}{2005}\natexlab{}.
\newblock \showarticletitle{{The Influence of Migration Sizes and Intervals on
  Island Models}}. In \bibinfo{booktitle}{\emph{Proceedings of the 7th Annual
  Conference on Genetic and Evolutionary Computation}}.
  \bibinfo{publisher}{ACM}, \bibinfo{pages}{1295--1302}.
\newblock
\href{https://doi.org/10.1145/1068009.1068219}{doi:\nolinkurl{10.1145/1068009.1068219}}


\bibitem[Storn and Price(1997)]%
        {storn1997}
\bibfield{author}{\bibinfo{person}{Rainer Storn} {and} \bibinfo{person}{Kenneth
  Price}.} \bibinfo{year}{1997}\natexlab{}.
\newblock \showarticletitle{{Differential Evolution -- A Simple and Efficient
  Heuristic for global Optimization over Continuous Spaces}}.
\newblock \bibinfo{journal}{\emph{Journal of Global Optimization}}
  \bibinfo{volume}{11}, \bibinfo{number}{4} (\bibinfo{year}{1997}),
  \bibinfo{pages}{341--359}.
\newblock
\href{https://doi.org/10.1023/a:1008202821328}{doi:\nolinkurl{10.1023/a:1008202821328}}


\bibitem[Talukdar et~al\mbox{.}(1998)]%
        {talukdar1998}
\bibfield{author}{\bibinfo{person}{Sarosh Talukdar}, \bibinfo{person}{Lars
  Baerentzen}, \bibinfo{person}{Andrew Gove}, {and} \bibinfo{person}{Pedro
  De~Souza}.} \bibinfo{year}{1998}\natexlab{}.
\newblock \showarticletitle{Asynchronous Teams: Cooperation Schemes for
  Autonomous Agents}.
\newblock \bibinfo{journal}{\emph{Journal of Heuristics}} \bibinfo{volume}{4},
  \bibinfo{number}{4} (\bibinfo{year}{1998}), \bibinfo{pages}{295--321}.
\newblock
\href{https://doi.org/10.1023/A:1009669824615}{doi:\nolinkurl{10.1023/A:1009669824615}}


\bibitem[Thompson(1933)]%
        {thompson1933}
\bibfield{author}{\bibinfo{person}{W.~R Thompson}.}
  \bibinfo{year}{1933}\natexlab{}.
\newblock \showarticletitle{{On the likelihood that one unknown probability
  exceeds another in view of the evidence of two samples}}.
\newblock \bibinfo{journal}{\emph{Biometrika}} \bibinfo{volume}{25},
  \bibinfo{number}{3--4} (\bibinfo{year}{1933}), \bibinfo{pages}{285--294}.
\newblock
\href{https://doi.org/10.1093/biomet/25.3-4.285}{doi:\nolinkurl{10.1093/biomet/25.3-4.285}}


\bibitem[van Stein(2026)]%
        {vanstein2026steering}
\bibfield{author}{\bibinfo{person}{Niki van Stein}.}
  \bibinfo{year}{2026}\natexlab{}.
\newblock \bibinfo{title}{{Opening the Black-Box Operator: Mechanistic
  Interpretability for LLM-Driven Algorithm Design}}.
\newblock
\showeprint[arxiv]{2612.16837}~[cs.AI]
\href{https://doi.org/10.48550/arXiv.2612.16837}{doi:\nolinkurl{10.48550/arXiv.2612.16837}}


\bibitem[van Stein and B{\"a}ck(2025)]%
        {vanstein2025}
\bibfield{author}{\bibinfo{person}{Niki van Stein} {and}
  \bibinfo{person}{Thomas B{\"a}ck}.} \bibinfo{year}{2025}\natexlab{}.
\newblock \showarticletitle{{LLaMEA: A Large Language Model Evolutionary
  Algorithm for Automatically Generating Metaheuristics}}.
\newblock \bibinfo{journal}{\emph{IEEE Transactions on Evolutionary
  Computation}} \bibinfo{volume}{29}, \bibinfo{number}{2}
  (\bibinfo{year}{2025}), \bibinfo{pages}{331--345}.
\newblock
\href{https://doi.org/10.1109/tevc.2024.3497793}{doi:\nolinkurl{10.1109/tevc.2024.3497793}}


\bibitem[van Stein et~al\mbox{.}(2026a)]%
        {vanstein2026}
\bibfield{author}{\bibinfo{person}{Niki van Stein}, \bibinfo{person}{Diederick
  Vermetten}, {and} \bibinfo{person}{Thomas B{\"a}ck}.}
  \bibinfo{year}{2026}\natexlab{a}.
\newblock \showarticletitle{{In-the-Loop Hyper-Parameter Optimization for
  LLM-Based Automated Design of Heuristics}}.
\newblock \bibinfo{journal}{\emph{ACM Transactions on Evolutionary Learning and
  Optimization}} \bibinfo{volume}{6}, \bibinfo{number}{4}
  (\bibinfo{year}{2026}), \bibinfo{pages}{1--26}.
\newblock
\href{https://doi.org/10.1145/3731567}{doi:\nolinkurl{10.1145/3731567}}


\bibitem[van Stein et~al\mbox{.}(2026b)]%
        {vanstein2026behaviour}
\bibfield{author}{\bibinfo{person}{Niki van Stein}, \bibinfo{person}{Haoran
  Yin}, \bibinfo{person}{Anna~V. Kononova}, \bibinfo{person}{Thomas B{\"a}ck},
  {and} \bibinfo{person}{Gabriela Ochoa}.} \bibinfo{year}{2026}\natexlab{b}.
\newblock \showarticletitle{{Behaviour Space Analysis of LLM-Driven
  Meta-Heuristic Discovery}}. In \bibinfo{booktitle}{\emph{Computational
  Intelligence}} \emph{(\bibinfo{series}{Communications in Computer and
  Information Science})}. \bibinfo{publisher}{Springer Nature Switzerland},
  \bibinfo{pages}{367--385}.
\newblock
\href{https://doi.org/10.1007/978-3-032-15635-8_23}{doi:\nolinkurl{10.1007/978-3-032-15635-8_23}}


\bibitem[Vermetten et~al\mbox{.}(2025)]%
        {vermetten2025}
\bibfield{author}{\bibinfo{person}{Diederick Vermetten},
  \bibinfo{person}{Furong Ye}, \bibinfo{person}{Thomas B{\"a}ck}, {and}
  \bibinfo{person}{Carola Doerr}.} \bibinfo{year}{2025}\natexlab{}.
\newblock \showarticletitle{{MA-BBOB: A Problem Generator for Black-Box
  Optimization Using Affine Combinations and Shifts}}.
\newblock \bibinfo{journal}{\emph{ACM Transactions on Evolutionary Learning and
  Optimization}} \bibinfo{volume}{5}, \bibinfo{number}{1}
  (\bibinfo{year}{2025}), \bibinfo{pages}{1--19}.
\newblock
\href{https://doi.org/10.1145/3673908}{doi:\nolinkurl{10.1145/3673908}}


\bibitem[Wright(1991)]%
        {wright1991}
\bibfield{author}{\bibinfo{person}{Alden~H. Wright}.}
  \bibinfo{year}{1991}\natexlab{}.
\newblock \showarticletitle{{Genetic Algorithms for Real Parameter
  Optimization}}.
\newblock In \bibinfo{booktitle}{\emph{Foundations of Genetic Algorithms}}.
  \bibinfo{publisher}{Elsevier}, \bibinfo{pages}{205--218}.
\newblock
\href{https://doi.org/10.1016/b978-0-08-050684-5.50016-1}{doi:\nolinkurl{10.1016/b978-0-08-050684-5.50016-1}}


\bibitem[Zhang et~al\mbox{.}(2024)]%
        {zhang2024importance}
\bibfield{author}{\bibinfo{person}{Rui Zhang}, \bibinfo{person}{Fei Liu},
  \bibinfo{person}{Xi Lin}, \bibinfo{person}{Zhenkun Wang},
  \bibinfo{person}{Zhichao Lu}, {and} \bibinfo{person}{Qingfu Zhang}.}
  \bibinfo{year}{2024}\natexlab{}.
\newblock \showarticletitle{Understanding the Importance of Evolutionary Search
  in Automated Heuristic Design with Large Language Models}. In
  \bibinfo{booktitle}{\emph{Parallel Problem Solving from Nature -- PPSN
  XVIII}} \emph{(\bibinfo{series}{Lecture Notes in Computer Science})}.
  \bibinfo{publisher}{Springer Nature Switzerland}, \bibinfo{pages}{185--202}.
\newblock
\href{https://doi.org/10.1007/978-3-031-70068-2_12}{doi:\nolinkurl{10.1007/978-3-031-70068-2_12}}


\bibitem[Zhao(2026)]%
        {zhao2026cogoptgendata}
\bibfield{author}{\bibinfo{person}{Haitong Zhao}.}
  \bibinfo{year}{2026}\natexlab{}.
\newblock \bibinfo{title}{{CogOptGen: A Constraint-Decomposition and
  Knowledge-Gating Framework for Black-Box Optimizer Generation}}.
\newblock
\href{https://doi.org/10.5281/zenodo.24673993}{doi:\nolinkurl{10.5281/zenodo.24673993}}
\newblock
\shownote{Code and data}.


\bibitem[Zhao et~al\mbox{.}(2027)]%
        {zhao2027cogoptgen}
\bibfield{author}{\bibinfo{person}{Haitong Zhao}, \bibinfo{person}{Yang Liu},
  \bibinfo{person}{Changsheng Zhang}, \bibinfo{person}{Peng Wang},
  \bibinfo{person}{Xiaolu Cheng}, {and} \bibinfo{person}{Xiaoshuang Xing}.}
  \bibinfo{year}{2027}\natexlab{}.
\newblock \showarticletitle{{CogOptGen: A constraint-decomposition and
  knowledge-gating framework for black-box optimizer generation}}.
\newblock \bibinfo{journal}{\emph{Results in Engineering}}
  \bibinfo{volume}{33} (\bibinfo{year}{2027}), \bibinfo{pages}{114635}.
\newblock
\href{https://doi.org/10.1016/j.rineng.2026.114635}{doi:\nolinkurl{10.1016/j.rineng.2026.114635}}


\bibitem[Zhuge et~al\mbox{.}(2024)]%
        {zhuge2024gptswarm}
\bibfield{author}{\bibinfo{person}{Mingchen Zhuge}, \bibinfo{person}{Wenyi
  Wang}, \bibinfo{person}{Louis Kirsch}, \bibinfo{person}{Francesco Faccio},
  \bibinfo{person}{Dmitrii Khizbullin}, {and} \bibinfo{person}{J{\"u}rgen
  Schmidhuber}.} \bibinfo{year}{2024}\natexlab{}.
\newblock \showarticletitle{{GPTSwarm: Language Agents as Optimizable Graphs}}.
  In \bibinfo{booktitle}{\emph{Proceedings of the 41st International Conference
  on Machine Learning}} \emph{(\bibinfo{series}{Proceedings of Machine Learning
  Research}, Vol.~\bibinfo{volume}{235})}. \bibinfo{publisher}{PMLR},
  \bibinfo{pages}{62743--62767}.
\newblock
\urldef\tempurl%
\url{https://proceedings.mlr.press/v235/zhuge24a.html}
\showURL{%
\tempurl}


\end{thebibliography}



\section*{Supplementary material}

# The Language Model Proposes, the Swarm Refines: Automated Design of Optimization Algorithms

Supplementary material

This material gives the details behind the paper. It begins with the exact requests to the model (Section S1) and the rules of SwarmRefine as formulas (Section S2). Then it follows one run piece by piece, with its own algorithms and numbers (Section S3). The last three sections give the values of the result figures (Section S4), the setting of the experiments and their tests (Section S5), and the comparison with LLaMEA (Section S6).

**From the paper to this material**

| | |
|---|---|
| **Figure 2** | the same run, piece by piece: Section S3 |
| **Figure 3** | Table S25 |
| **Figure 4a** | Table S13 |
| **Figure 5** | Table S9 |
| **Figure 6a** | Table S12 |
| **Figure 6b** | Tables S9 and S19 |
| **Figure 6c** | Section S4.4 |
| **Table 2** | Tables S17 and S19 |
| **Table 4** | Table S31 |
| **Results told in words** | Table S15 |
| **Statistical tests** | Tables S18 and S19 |
| **Each of the 24 functions** | Table S34 |
| **100 combinations** | Table S33 |
| **Processor hours and tokens** | Table S22 |
| **How LLaMEA-HPO was run** | Section S6.4 |
| **Equal processor hours** | Table S23 |

# S1 The requests to the model

The texts are printed as they were sent; the line breaks at the margin and the marks are ours. A <name> on yellow is what the system fills in, and a <code> in an outline is what the model fills in.

## S1.1 SwarmRefine

Every call sends this text and nothing else: only the random seed changes from one call to the next. The request calls the components *parts*.

**SwarmRefine to the model** — the same text in every call

````
You are a highly skilled computer scientist in the field of natural computing. Your task is to design novel metaheuristic
algorithms to solve black box optimization problems.
The algorithm is evaluated on the BBOB test suite of 24 noiseless functions, functions f1 to f24, in dimension 5, with a
budget of 10000 function evaluations per run. Each function has a search space between -5.0 (lower bound) and 5.0 (upper
bound) in every coordinate. The score of a run is the area over its convergence curve (AOCC): it is higher the sooner the
best value found gets close to the optimum, up to a precision of 1e-8. 1.0 is the best.

The algorithm is made of PARTS: top-level Python functions that take one argument, s, the memory they share. The parts
exchange information only through attributes of s, so any part can be replaced by another version of it. One of them is
`run(s)`, the main loop, which calls the others by name. When `run` begins, s already has: s.f(x), which evaluates a numpy
array of length s.dim (clipped to the bounds) and returns a float; s.dim; s.lb and s.ub, arrays with the bounds; s.budget,
the evaluations this run has; s.used, the evaluations spent so far; s.best and s.x_best, the best value found and its point.
These are kept up to date by s.f. When the budget is spent the run ends by itself; if `run` returns before, it is started
again with a new s and the evaluations left.
numpy is available as np, and math and random too. Only these modules may be imported: numpy, math, random, statistics,
itertools, operator, heapq, copy, collections, functools, typing, dataclasses, abc, bisect, enum, numbers, time. Not
available: getattr, setattr, eval, exec, open, globals. The code must be complete and must run without errors.

Design a complete algorithm that is strong on many kinds of functions. Split it in 4 to 8 parts, `run` included, so that
each part holds one decision of the algorithm (each one could be replaced without touching the others). Write, before each
part, a comment with the attributes of s it reads and writes. One of the parts is `adapt(s)`: it adjusts the numbers that
control the search by itself during the run, from what the run has observed, and `run` calls it regularly. Starting values
and rates are written in the parts that use them. Answer in this format:
# Description: <one line with the main idea>
```python
<the parts>
```
````

## S1.2 LLaMEA

The first request holds the task and an example, which is a random search. The sentence on the modules that may be imported is ours, and the rest is LLaMEA's.

**LLaMEA to the model** first request

````
You are a highly skilled computer scientist and Python expert.

    The optimization algorithm should handle a wide range of tasks, which is evaluated on the BBOB test suite of 24 noiseless functions. Your task is to write the optimization algorithm in Python code. The code should contain an `__init__(self, budget, dim)` function and the function `def __call__(self, func)`, which should optimize the black box function `func` using `self.budget` function evaluations.
    The func() can only be called as many times as the budget allows, not more. Each of the optimization functions has a search space between -5.0 (lower bound) and 5.0 (upper bound). The dimensionality can be varied.
    Only these modules may be imported: numpy, math, random, statistics, itertools, operator, heapq, copy, collections, functools, typing, dataclasses, abc, bisect, enum, numbers, time.    ours
    Give an excellent and novel heuristic algorithm to solve this task and also give it a one-line description with the main idea.

An example of such code (a simple random search), is as follows:
```
import numpy as np

class RandomSearch:
    def __init__(self, budget=10000, dim=10):
        self.budget = budget
        self.dim = dim
        self.f_opt = np.inf
        self.x_opt = None

    def __call__(self, func):
        for i in range(self.budget):
            x = np.random.uniform(func.bounds.lb, func.bounds.ub)

            f = func(x)
            if f < self.f_opt:
                self.f_opt = f
                self.x_opt = x

        return self.f_opt, self.x_opt
```

Provide the Python code and a one-line description with the main idea (without enters). Give the response in the format:
# Description: <short-description>
# Code:
```python
<code>
```
````

Every later request repeats the task without the example, up to “the main idea”, and goes on with the text below. The name, the description, the code and the score are those of the best algorithm so far, so they change when a better one is found.

**LLaMEA to the model** every later request

````
The current population of algorithms already evaluated (name, description, score) is:
<name>: <description> (Score: <score>)

The selected solutions to update are:

# 1
## Description:
     <description>
## With Code
```python
<code>
```
## Feedback:
````

````
     The algorithm <name> got an average Area over the convergence curve (AOCC, 1.0 is the best) score of <score> with
     standard deviation <deviation>

Refine the strategy of the selected solution to improve it.
Provide the Python code and a one-line description with the main idea (without enters). Give the response in the format:
# Description: <short-description>
# Code:
```python
<code>
```
````

While no algorithm has run, the feedback is empty, and the error of the algorithm follows it:

**LLaMEA to the model** — while no algorithm has run

````
## Feedback:

## Error:
     <error>
On line <n>: <line>.
````

## S1.3 LLaMEA-HPO

The first request also asks for the domain of each parameter, which SMAC then searches. The sentence on the modules is ours here too.

**LLaMEA-HPO to the model** — first request

````
You are a highly skilled computer scientist in the field of natural computing. Your task is to design novel metaheuristic
algorithms to solve black box optimization problems.

The optimization algorithm should handle a wide range of tasks, which is evaluated on the BBOB test suite of 24 noiseless
functions. Your task is to write the optimization algorithm in Python code. The code should contain an `__init__(self,
budget, dim)` function with optional additional arguments and the function `def __call__(self, func)`, which should optimize
the black box function `func` using `self.budget` function evaluations.
The func() can only be called as many times as the budget allows, not more. Each of the optimization functions has a search
space between -5.0 (lower bound) and 5.0 (upper bound). The dimensionality can be varied.
Only these modules may be imported: numpy, math, random, statistics, itertools, operator, heapq, copy, collections,      ours
functools, typing, dataclasses, abc, bisect, enum, numbers, time.

In addition, any hyper-parameters the algorithm uses will be optimized by SMAC, for this, provide a Configuration space as
Python dictionary (without the dim and budget parameters) and include all hyper-parameters in the __init__ function header.
An example configuration space is as follows:

```python
{
    "float_parameter": (0.1, 1.5),
    "int_parameter": (2, 10),
    "categoral_parameter": ["mouse", "cat", "dog"]
}
```

Give an excellent and novel heuristic algorithm including its configuration space to solve this task and also give it a
one-line description, describing the main idea.

An example of such code (a simple random search), is as follows:
```python
import numpy as np

class RandomSearch:
    def __init__(self, budget=10000, dim=10):
        self.budget = budget
        self.dim = dim

    def __call__(self, func):
        self.f_opt = np.inf
        self.x_opt = None
        for i in range(self.budget):
````
````

````
            x = np.random.uniform(func.bounds.lb, func.bounds.ub)

            f = func(x)
            if f < self.f_opt:
                self.f_opt = f
                self.x_opt = x

        return self.f_opt, self.x_opt
```

Give the response in the format:
# Description: <short-description>
# Code: <code>
# Space: <configuration_space>
````

The later requests repeat the task, again without the example, and go on with the text below. The line that begins “You already tried” appears only for an algorithm scored with the values that the model wrote, because its domains could not be read or because it failed with them, one line for each. Its error is always the same: “The configuration space was not properly formatted or not present in your answer. The evaluation was done on the default configuration.” When an algorithm does not run, its error is given as in LLaMEA, and the feedback can hold it too: “An exception occurred: <error>.”

**LLaMEA-HPO to the model** — every later request

````
The current population of algorithms already evaluated (name, description, score) is:
<name>: <description> (Score: <score>)
You already tried <name>, with score: <score> with error: <error>

The selected solutions to update are:

# 1
## Description:
     <description>
## With Code
```python
<code>
```
## Feedback:
     The algorithm <name> got an average Area over the convergence curve (AOCC, 1.0 is the best) score of <score> with optimal hyperparameters <configuration>.

Either refine or redesign to improve the solution (and give it a distinct one-line description).
Give the response in the format:
# Description: <short-description>
# Code: <code>
# Space: <configuration_space>
````

# S2 The rules of SwarmRefine as formulas

The paper gives the rules in words, and this section writes them as formulas. Here $\theta$ is a configuration of an algorithm $a$, that is, one value for each of its parameters. $T$ is the time of the search and $t$ is the time since its start.

**The score.** Let $y_i$ be the lowest error, $f(x) - f^*$, that a run has found after $i$ of its $E$ evaluations, limited to the range from $10^{-8}$ to $10^2$. The score of the run is

$$\text{AOCC} = 1 - \frac{1}{E} \sum_{i=1}^{E} \frac{8 + \log_{10} y_i}{10}.$$

A run that ends before its last evaluation keeps its last $y_i$ for the rest. In LLaMEA’s code, which we use, a run that makes all its evaluations leaves out the last term of the sum. A test of an algorithm is 24 of these runs, one on each function, and its score is their mean.
````

**Calls.** An agent that is free decides whether to call the model by counting the calls that are waiting for their answer. Let $b$ be the calls that are left and $\bar{d}$ the mean time of the answers received; before the first answer, $\bar{d} = t$. The agent makes a call if fewer than

$$\max\left(1,\ \left\lceil \frac{b\,\bar{d}}{(T - t)/2} \right\rceil\right)$$

calls are waiting. With this number of calls at once, the $b$ calls are spent in half of the time left.

**The estimate.** Each configuration has an estimate $m$ of its score, with variance $v$. An initial configuration with $n$ tests of mean $\bar{x}$ has $m = \bar{x}$ and $v = \sigma^2/n$, where $\sigma^2$ is the variance of one test. A configuration accepted with a gain $g$ over its parent starts from

$$m = m_{\text{parent}} + g, \qquad v = v_{\text{parent}} + \sigma^2.$$

The $n$ tests that it receives later, of mean $\bar{x}$, correct both values:

$$w = \frac{v}{v + \sigma^2/n}, \qquad m \leftarrow m + w\,(\bar{x} - m), \qquad v \leftarrow (1 - w)\,v.$$

The test that decided its acceptance is not one of these $n$.

The variance of one test, $\sigma^2$, is that of the scores of one configuration over instances, pooled over the configurations with more than one score. Until there is such a configuration, it is the variance of the scores that enter the estimates, or 1 if there is only one.

The estimates are computed again from all the tests at each decision. Therefore, a later test of a parent also moves the configurations that come from it. Until the agents join, each one uses only the first tests of all the algorithms and its own tests.

**Choose.** The agent takes the configuration of highest $m$ of each algorithm and draws a value for it from the normal distribution $\mathcal{N}(m, v)$. The highest value gives the algorithm. Then the same draw, among all the configurations of that algorithm, gives the parent.

**Repair.** An answer without readable code, or without the function `run`, is discarded without a repair. The others are read as a syntax tree, with Python's own parser. The error names a line, and the agent takes the innermost statement of the tree on that line and replaces it whole. An empty statement takes its place. If the statement is a condition, the same condition with its branch never taken, or always taken, can take its place too.

When the error is an attribute that does not exist, Repair gives it a value. It tries 0, 1, none, an empty list, an empty dictionary, the dimension, the budget, the best value and its point, and the two bounds. These are the neutral values and the quantities that every algorithm receives.

**Change.** One parameter $x$ of the parent, any of them with the same chance, becomes

$$x' = x \cdot 2^{\,s\,r}, \qquad s \in \{-1, +1\} \text{ with equal chance}, \quad r \text{ uniform in } [0, 1).$$

An integer is rounded and moves by at least one. A change is not made if it would take an integer under 1, or leave any parameter outside $10^{-9}$ to $10^{9}$ in absolute value.

**Accept.** The configuration and its parent are compared on one instance, and the configuration is accepted if its score is higher. Let $n$ be the number of instances on which the parent was tested in earlier comparisons; its first test does not count. The comparison uses each of them with probability $1/(n + 1)$, and a new one with the same probability. A configuration equal to its parent, or already tested in the record that the agent uses, is not tested, and the agent goes on to its next choice.

**Sequential halving.** SwarmRefine selects in this way twice: first the algorithm $a^*$ on which the agents join, and later the final algorithm. Round $k = 1, 2, \ldots$ brings the tests of every configuration that is left to $2^{k-1}$ instances, the same for all. The half with the highest means goes on, rounded up, until one is left. A test that fails counts as 0.

The first selection takes the best configurations of all the algorithms, by the tests of all the agents, and the agents wait for it within $T$. A separate process, which is not an agent, marks when the agents stop working apart and runs the two selections.

**Join.** The agents join on $a^*$ with a common record. It starts with the initial configuration of $a^*$ and the best one of each agent. Each of these is tested once more, on the instance of the first tests, and starts from that score as an initial configuration. One that fails does not enter, and equal configurations enter once. From then on the agents share all the tests, and they choose the parent as above, among the configurations of $a^*$.

There are two moves. A *crossover* draws another configuration in the same way as the parent and takes from it some of the $D$ components in which the two differ. How many it takes is uniform in $1, \ldots, D$, and so is which ones. The code outside the functions counts as one component.

A *difference move* draws two other configurations with equal chance. With $\theta^+$ the one of higher estimate and $\theta^-$ the other, every parameter $k$ of the parent moves together:

$$\theta'_k = \theta_k \left( \frac{\theta_k^+}{\theta_k^-} \right)^r, \qquad r \text{ uniform in } [0, 1), \text{ the same for all } k.$$

Integers are rounded and stay at 1 or more, with no minimum step, and the limit of $10^{-9}$ to $10^9$ does not apply to this move.

The two moves are tried in a random order, and the second only if the first is not possible. A difference move that changes nothing counts as possible, and the step is dropped. If the common record starts with the initial configuration alone, or with only one other that differs from it in a single component, no move is possible and the agents test nothing more.

**Compare.** Let $K$ be the number of algorithms that run. The final comparison is a sequential halving among three groups: the best configuration of each algorithm, which are $K$; the $K$ other configurations of highest estimate from the time apart; and up to $2K$ of highest estimate from the common record.

**Instances.** Table S1 gives the instances of each use. During the search, the seed of a run is 10,000 plus the number of its instance. The two selections use the same instances, in the same order. The configuration left at the end can be tested up to instance 1111, which decides nothing. The functions are the BBOB functions [2] of IOHexperimenter [1], version 0.4.2.

**Table S1:** The instances of the functions, by use. The scores that the paper reports are on other instances than those of the search.

| Use | Instances |
| --- | --- |
| **The search of SwarmRefine** | |
| First test of every algorithm | 200 |
| Tests that accept a configuration | from 1000 on; the highest in the 20 runs compared with LLaMEA is 11,461 |
| The two selections | 600 to 855 |
| **The scores that the paper reports** | |
| Systems compared with live calls, and the two sources of algorithms (Table S25) | 60,326 to 60,350, with seeds 421 to 423 |
| Experiments on the recordings | sets of 25 between 501,451 and 501,700, with three seeds each |
| **The search of LLaMEA** | |
| Its own scores | 1 to 3, with seeds 0 to 2 |

**Starting again.** An algorithm can return, or fail, with evaluations left. It is then started again with a new memory, which holds how many are left. When a later start makes no evaluation, the algorithm begins once more as at the first time: its memory says 10,000, although it can spend only the ones left. The run ends if that beginning, or the first start, makes no evaluation. In a test, a run in which a start fails counts as a run with an error in two cases only: a start makes no evaluation, or the last evaluation is spent exactly when a start ends.

# S3 One run, piece by piece

We follow the run that Figure 2 of the paper shows, with 72 agents, 100 calls and 39 minutes. It is an example, and none of the results uses it. All the values below are read from its records. The scores are those that the run measured itself during the search, on other instances than those of the paper's results.

## S3.1 Write: what the model returns

The 100 calls returned 53 algorithms that run as written and 47 that do not. We print the answer to call 18 whole, because the run returns a configuration of this algorithm. It is a differential evolution with a local search, in six components. Its first score, 0.420, was the fifth highest of the 68 algorithms that run, 15 of them after a repair. Its description names a migration between several populations, and the code has none; only the code is tested.

The marks in the code are ours. A **`0.4`** on yellow is a parameter that the swarm changed later, with the value returned at the right, and a `0.4` in an outline is one that it left as written. They are the 37 rows of Table S8.

**Algorithm 18, as the model wrote it** at the right, the value that the run returns

````
# Description: A hybrid evolutionary algorithm combining differential evolution (DE) with self-adaptive mutation/crossover and a multi-population migration strategy, enhanced by local search and adaptive restarts based on progress monitoring.

```python
import numpy as np
import random
import math
import copy
from typing import List, Tuple, Optional
````

**init_population**

```python
def init_population(s):
    # Reads: s.dim, s.lb, s.ub, s.population_size
    # Writes: s.population (list of points), s.fitness (list of floats), s.generation
    # Initializes population uniformly at random, evaluates it, sorts by fitness
    s.population = []
    s.fitness = []
    s.generation = 0

    pop_size = s.population_size
    lb = s.lb
    ub = s.ub
    dim = s.dim

    for _ in range(pop_size):
        x = lb + (ub - lb) * np.random.rand(dim)
        fx = s.f(x)
        s.population.append(x.copy())
        s.fitness.append(fx)

    # Sort population by fitness (minimization)
    idx = np.argsort(s.fitness)
    s.population = [s.population[i] for i in idx]
    s.fitness = [s.fitness[i] for i in idx]

    # Update best
    s.best = s.fitness[0]
    s.x_best = s.population[0].copy()
```
```

**mutation**

```python
def mutation(s):
    # Reads: s.population, s.generation, s.mutation_factor, s.crossover_rate
    # Writes: s.trial_population (list of candidate solutions)
    # Generates trial vectors using DE/current-to-best/1 with adaptive parameter control
    pop = s.population
    pop_size = len(pop)
    dim = s.dim
    F = s.mutation_factor
    CR = s.crossover_rate

    trial_population = []

    for i in range(pop_size):
        # Select three distinct indices r1, r2, r3 ≠ i
        indices = list(range(pop_size))
        indices.remove(i)
        r1, r2, r3 = random.sample(indices, 3)

        # Select best index (use top 10% for stability)
        top_count = max(1, pop_size // 10)                    10 → 7
        best_idx = random.randint(0, top_count - 1)

        x_i = pop[i]
        x_r1 = pop[r1]
        x_r2 = pop[r2]
        x_r3 = pop[r3]
        x_best = pop[best_idx]

        # DE/current-to-best/1 strategy: v = x_i + F*(x_best - x_i) + F*(x_r1 - x_r2)
        v = x_i + F * (x_best - x_i) + F * (x_r1 - x_r2)

        # Binomial crossover
        u = np.copy(x_i)
        j_rand = random.randint(0, dim - 1)
        for j in range(dim):
            if random.random() < CR or j == j_rand:
                u[j] = v[j]

        # Ensure bounds
        u = np.clip(u, s.lb, s.ub)
        trial_population.append(u)

    s.trial_population = trial_population
```

**recombination**

```python
def recombination(s):
    # Reads: s.population, s.trial_population, s.fitness, s.used, s.budget
    # Writes: s.population, s.fitness, s.best, s.x_best, s.used, s.improvement_counter
    # Selects better of parent and trial (greedy), updates statistics
    pop = s.population
    trial_pop = s.trial_population
    new_pop = []
    new_fit = []
    improve = 0

    for i in range(len(pop)):
        trial = trial_pop[i]
        fx_trial = s.f(trial)
        fx_parent = s.fitness[i]

        if fx_trial < fx_parent:
            new_pop.append(trial.copy())
            new_fit.append(fx_trial)
            improve += 1
            # Update best if improved
            if fx_trial < s.best:
                s.best = fx_trial
                s.x_best = trial.copy()
        else:
```

```
            new_pop.append(pop[i].copy())
            new_fit.append(fx_parent)

    # Update population and fitness lists
    s.population = new_pop
    s.fitness = new_fit

    # Sort again for consistent ordering (not strictly needed, but improves selection)
    idx = np.argsort(s.fitness)
    s.population = [s.population[i] for i in idx]
    s.fitness = [s.fitness[i] for i in idx]

    s.improvement_counter = improve


def adapt(s):                                                                                    adapt
    # Reads: s.generation, s.population_size, s.improvement_counter, s.initial_mutation_factor,
    #        s.initial_crossover_rate, s.mutation_factor, s.crossover_rate, s.restart_threshold,
    #        s.adapt_step, s.restart_counter
    # Writes: s.mutation_factor, s.crossover_rate, s.restart_counter, s.adapt_step,
    #         s.population_size, s.learning_rate
    # Self-adapts mutation/crossover rates and population size based on recent progress
    gen = s.generation
    pop_size = len(s.population)
    improvement_rate = s.improvement_counter / pop_size

    # Adaptive F: decreases if high improvement (too chaotic), increases if low (stagnant)
    if improvement_rate > 0.4:                                                                   0.4 → 15  never true
        s.mutation_factor = max(0.1, s.mutation_factor * (1 - s.adapt_step * 0.3))               0.1 → 0.106  0.3 → 0.115
    elif improvement_rate < 0.1:                                                                 0.1 → 0.0224
        s.mutation_factor = min(1.0, s.mutation_factor * (1 + s.adapt_step * 0.3))               1 → 0.936  0.3 → 0.721

    # Adaptive CR: increases when improvement is recent but not too fast
    if 0.1 <= improvement_rate <= 0.4:                                                           0.1 → 0.135  0.4 → 0.49
        s.crossover_rate = min(1.0, s.crossover_rate + s.adapt_step * 0.1)                       0.1 → 0.124
    else:
        s.crossover_rate = max(0.0, s.crossover_rate - s.adapt_step * 0.05)                      0.05 → 0.192

    # Restart logic: if no improvement for many generations, trigger restart
    if improvement_rate < s.restart_threshold:
        s.restart_counter += 1
    else:
        s.restart_counter = 0

    if s.restart_counter >= 5:  # no improvement for 5 generations
        # Reduce population and restart more aggressively
        s.restart_counter = 0
        s.population_size = max(10, int(s.population_size * 0.8))
        # Reset adaptation step to encourage exploration
        s.adapt_step = min(0.2, s.adapt_step * 1.2)                                              0.2 → 0.196  1.2 → 1.22

    # Slight increase of adapt_step over time to keep learning dynamic
    s.adapt_step = min(0.5, s.adapt_step * (1 + 1e-4))                                           0.0001 → 8.38e-05


def local_search(s):                                                                             local_search
    # Reads: s.population, s.fitness, s.lb, s.ub, s.dim, s.used, s.budget, s.x_best, s.best
    # Writes: s.population, s.fitness, s.used, s.best, s.x_best
    # Applies Nelder-Mead-like local search to top 5% of population (but budget permitting)
    pop_size = len(s.population)
    dim = s.dim
    top_k = max(1, pop_size // 20)  # top 5%
    budget_left = s.budget - s.used
    local_budget = min(100, budget_left // 2)  # at most half remaining budget                   100 → 61

    if local_budget < dim + 1:
        return  # insufficient budget

    # Start from top 5%
```

```python
    for i in range(top_k):
        if s.used + local_budget >= s.budget:
            break

        x0 = s.population[i].copy()
        fx0 = s.fitness[i]

        # Simple gradient-free local search: coordinate search with adaptive step
        step = 0.5 * (s.ub - s.lb)                                            0.5 → 3.54
        improved = True

        while improved and s.used + dim * 2 < s.budget and local_budget > 0:
            improved = False
            for j in range(dim):
                # Try +/- directions
                for sign in [-1, 1]:
                    if local_budget <= 0:
                        break
                    x_try = x0.copy()
                    x_try[j] = np.clip(x0[j] + sign * step[j], s.lb[j], s.ub[j])
                    fx_try = s.f(x_try)
                    local_budget -= 1
                    if fx_try < fx0:
                        x0 = x_try
                        fx0 = fx_try
                        improved = True
                        if fx0 < s.best:
                            s.best = fx0
                            s.x_best = x0.copy()

            # Shrink step
            step *= 0.7                                                       0.7 → 8.2
            if np.all(step < 1e-6 * (s.ub - s.lb)):
                break

        # Replace original if better
        idx = np.argsort(s.fitness)[:top_k].tolist()
        orig_idx = idx[i]
        if fx0 < s.fitness[orig_idx]:
            s.population[orig_idx] = x0.copy()
            s.fitness[orig_idx] = fx0

    # Re-sort
    idx = np.argsort(s.fitness)
    s.population = [s.population[i] for i in idx]
    s.fitness = [s.fitness[i] for i in idx]
```

---

```python
def run(s):                                                                   run
    # Reads: s.f, s.dim, s.lb, s.ub, s.budget, s.used, s.best, s.x_best
    # Writes: s.population, s.fitness, s.generation, s.trial_population,
    #         s.improvement_counter, s.restart_counter, s.mutation_factor,
    #         s.crossover_rate, s.adapt_step, s.population_size
    # Main loop: initializes, iterates mutation → recombination → adapt → (local search) → repeat

    # Set initial parameters if not present (first run)
    if not hasattr(s, 'mutation_factor'):
        s.mutation_factor = s.initial_mutation_factor = 0.8                   0.8 → 0.723
        s.crossover_rate = s.initial_crossover_rate = 0.9                     0.9 → 2.69
        s.adapt_step = 0.05                                                   0.05 → 0.238
        s.restart_threshold = 0.05                                            0.05 → 0.0308
        s.population_size = max(20, 5 * s.dim)                                20 → 10
        s.restart_counter = 0

    # Ensure population exists (restart)
    if not hasattr(s, 'population') or len(s.population) == 0:
        init_population(s)
```

````python
    # Main loop: until budget exhausted
    while s.used < s.budget:
        # Mutation step
        mutation(s)

        # Recombination & selection
        recombination(s)

        # Local search (every 5 generations to save budget)
        if s.generation % 5 == 0:                                        5 → 153
            local_search(s)

        # Adapt parameters
        adapt(s)

        # Update generation
        s.generation += 1

        # Check for restart (via adapt, or forced restart every 200 gen if stuck)
        if s.restart_counter >= 3 or (s.generation % 200 == 0 and s.improvement_counter < 2):      3 → 4  200 → 43
            # Reinitialize top portion with randomness to escape local optima
            pop_size = len(s.population)
            top = int(0.2 * pop_size)
            for i in range(top, pop_size):
                x = s.lb + (s.ub - s.lb) * np.random.rand(s.dim)
                fx = s.f(x)
                s.population[i] = x.copy()
                s.fitness[i] = fx
            idx = np.argsort(s.fitness)
            s.population = [s.population[i] for i in idx]
            s.fitness = [s.fitness[i] for i in idx]
            s.restart_counter = 0
            s.mutation_factor = s.initial_mutation_factor
            s.crossover_rate = s.initial_crossover_rate

    # Loop exits when budget spent (no explicit return)
```
````

## S3.2 Repair: an answer that does not run

Of the 47 algorithms that did not run, 15 were repaired and 32 discarded, and none of them cost a call. Table S2 lists the 15: the error of the algorithm as written, what the repair takes out or gives, and the score of its first test. Repair makes an algorithm run, and the tests decide how good it is.

For example, in algorithm 23 the model creates a counter under a name that begins with a space, and reads it without the space. The repair never enters the branch where the error arises, and the algorithm gets the second highest first score of the 68. In contrast, an error that arises while a point is evaluated, as with a point of another size, names no statement of the algorithm, and the algorithm is discarded.

The statement that Figure 2b of the paper shows is that of algorithm 25. Here it is in its place, in the code of the component. The agent takes it out whole, and the rest stays as the model wrote it.

**Algorithm 25, component `local_search`** what Repair takes out is struck through

```python
def local_search(s):
    # Reads: s.x_best, s.best, s.ls_step, s.f, s.used, s.budget, s.dim
...
    # Coordinate-wise descent (Hooke-Jeeves style)
    improved = True
    for _ in range(3):  # up to 3 cycles
        if not improved:
            break
        improved = False
        for j in range(s.dim):
```
```

```
            for direction in [-1, 1]:
                x_candidate = np.copy(x_local)
                x_candidate[j] += direction * step        takes out
                # Clamp
                x_candidate = np.clip(x_candidate, s.lb, s.ub)
                f_candidate = s.f(x_candidate)
                s.used += 1
                if f_candidate < f_local:
...
```

**Table S2:** The 15 algorithms repaired in the run, by the number of their call. Repair takes out a statement, gives a value to an attribute that does not exist, or never enters a branch. The score is that of the first test. A line that ends in dots is cut here.

| | Error as written | What the repair does | Score |
|---|---|---|---|
| **2** | `AttributeError: 'Memory' object has no attribute 'pop_size'` | gives `s.pop_size = s.budget` | 0.094 |
| **4** | `ValueError: setting an array element with a sequence. The requested array has an inhomogeneo...` | takes out `scale = np.std(s.pop, axis=0, ddof=1).clip(min=0.01 * np.ptp(s.ub - s.lb))`<br>takes out `noise = np.random.normal(0, 0.3 * scale)`<br>takes out `v += noise` | 0.201 |
| **9** | `KeyError: 'elite_ratio'` | takes out `elite_count = max(1, int(s.params['elite_ratio'] * pop_size))`<br>takes out `elite_set = set(np.argsort(s.f_pop)[:elite_count])` | 0.147 |
| **10** | `UnboundLocalError: cannot access local variable 'run_with_refine' where it is not associated...` | takes out `run = run_with_refine` | 0.223 |
| **19** | `AttributeError: 'Memory' object has no attribute 'npop'` | gives `s.npop = s.budget` | 0.094 |
| **22** | `IndexError: invalid index to scalar variable.` | takes out `v_rand = a + s.F[i] * (b - c)`<br>takes out `v_best = s.x_best + s.F[i] * (s.x_best - pop[i])`<br>takes out `v = v_best`<br>and 4 more | 0.078 |
| **23** | `KeyError: 'stagnation_counter'` | never enters `if state['stagnation_counter'] >= 25 and s.n_p >= 16:` | 0.461 |
| **25** | `ValueError: setting an array element with a sequence.` | takes out `x_candidate[j] += direction * step` | 0.211 |
| **32** | `IndexError: index 18 is out of bounds for axis 0 with size 15` | takes out `p1 = t1 if s.f_population[t1] <= s.f_population[t2] else t2` | 0.092 |
| **48** | `ValueError: math domain error` | takes out `s.damp = dim * (1.0 + 2.0 * max(0, math.sqrt(np.linalg.norm(s.ps) / math.sqrt(dim) - 1.0) / ...`<br>takes out `s.damp = dim * (1.0 + 2.0 * max(0, math.sqrt(np.linalg.norm(s.ps) / math.sqrt(dim) - 1.0) / ...` | 0.237 |
| **49** | `AttributeError: 'Memory' object has no attribute 'popsize'` | gives `s.popsize = s.dim` | 0.173 |
| **50** | `ValueError: too many values to unpack (expected 2)` | takes out `r1, r2 = select_parents(s, target_idx)`<br>takes out `x_r1, x_r2 = (s.pop[r1][0], s.pop[r2][0])`<br>takes out `return x_best + s.mutation_factor * (x_r1 - x_r2)`<br>and 1 more | 0.039 |
| **51** | `the name dir is not available` | takes out `diff = s.pop[idx] - s.x_mean if 'x_mean' in dir(s) else s.pop[idx] - x_mean` | 0.116 |
| **81** | `IndexError: list index out of range` | takes out `x_mean += weights[i] * mu_best[i]` | 0.134 |
| **93** | `TypeError: unsupported operand type(s) for +: 'NoneType' and 'float'` | takes out `trial[j] = s.mutants[j]`<br>takes out `v = s.x_best + sigma * np.random.randn(s.dim)`<br>takes out `s.mutants = v`<br>and 3 more | 0.049 |

## S3.3 Choose: where an agent puts its tests

Table S3 shows one agent at the moment when the agents stop working apart. It gives the algorithms with the six highest estimates, one from the middle and the last one. The first 18 changes of this agent went to algorithm 1; then 23 went to algorithm 11, one to algorithm 23 and 147 to algorithm 18.

We show this agent because its best configuration of algorithm 18 had the highest estimate, so it is not a typical one. The 72 agents put 49 % of their 13,918 changes on algorithm 11, and the median agent put 8 % of its own on algorithm 18.

**Table S3:** One agent before the agents join: estimate of the best configuration of an algorithm, and the changes it tried on it. The standard error is that of the estimate, the square root of its variance $v$ (Section S2).

| Algorithm | Minute it came | Estimate | Std. error | Changes tried | Accepted |
|---:|---:|---:|---:|:---|---:|
| 18 | 4 | 0.566 | 0.019 | 147 | 33 |
| 94 | 23 | 0.479 | 0.023 | 0 | 0 |
| 11 | 3 | 0.462 | 0.009 | 23 | 2 |
| 84 | 20 | 0.445 | 0.023 | 0 | 0 |
| 23 | 6 | 0.433 | 0.016 | 1 | 0 |
| 89 | 21 | 0.414 | 0.023 | 0 | 0 |
| 24 | 6 | 0.186 | 0.023 | 0 | 0 |
| 50 | 12 | 0.039 | 0.023 | 0 | 0 |

## S3.4 Change: ten changes in a row

Table S4 gives the first ten changes that the same agent tried on algorithm 18. Each one multiplies or divides one parameter by a factor of at most 2, and the new configuration is compared with its parent on one instance. Three of the ten score higher and are accepted. The other seven are discarded: two lower the score, and five leave it as it was.

**Table S4:** The first ten changes of one agent on algorithm 18. The parameter is the marked constant, on yellow if the change is accepted.

| | | Parameter | | Score | | |
|:---|:---|---:|---:|---:|---:|:---|
| Component | Line, as the model wrote it | from | to | parent | new | |
| `adapt` | `s.adapt_step = min(0.2, s.adapt_step * 1.2)` | 0.2 | 0.183 | 0.478 | 0.478 | ○ discarded |
| `run` | `s.mutation_factor = s.initial_mutation_factor = 0.8` | 0.8 | 1.02 | 0.435 | 0.283 | ○ discarded |
| `run` | `s.population_size = max(20, 5 * s.dim)` | 20 | 34 | 0.435 | 0.457 | ● **accepted** |
| `adapt` | `s.adapt_step = min(0.5, s.adapt_step * (1 + 0.0001))` | 0.5 | 0.4 | 0.457 | 0.457 | ○ discarded |
| `local_search` | `while improved and s.used + dim * 2 < s.budget and (local_budget > 0):` | 2 | 1 | 0.457 | 0.457 | ○ discarded |
| `adapt` | `if improvement_rate > 0.4:` | 0.4 | 0.716 | 0.453 | 0.492 | ● **accepted** |
| `adapt` | `s.adapt_step = min(0.2, s.adapt_step * 1.2)` | 1.2 | 2.01 | 0.492 | 0.492 | ○ discarded |
| `adapt` | `s.crossover_rate = max(0.0, s.crossover_rate - s.adapt_step * 0.05)` | 0.05 | 0.0417 | 0.492 | 0.477 | ○ discarded |
| `mutation` | `top_count = max(1, pop_size // 10)` | 10 | 8 | 0.492 | 0.521 | ● **accepted** |
| `run` | `s.population_size = max(20, 5 * s.dim)` | 20 | 21 | 0.521 | 0.521 | ○ discarded |

## S3.5 Join: a crossover and a difference move

The last answer was tested at minute 25.6. Then the selection took 79 seconds and chose algorithm 18. The common record began with 46 configurations of it: the initial one and the best of each of 45 agents. From there to the algorithm returned there are 22 accepted moves, 11 crossovers and 11 difference moves.

Tables S5 and S6 show one of each. The records do not name the other configurations of a move. However, in these two moves only one choice of them gives the values recorded.

In the crossover, the parent and the other configuration differ in four components. The new one takes three of them, `mutation`, `adapt` and `local_search`, with their parameters, and leaves `run` as it is in the parent.

**Table S5:** A crossover: the nine parameters in which the two configurations differ, marked in their lines. In bold and on yellow, those that the new configuration takes from the other one.

| Component | Line, as the model wrote it | Parent | Other | New |
|---|---|---|---|---|
| mutation | `top_count = max(1, pop_size // 10)` | 6 | 10 | **10** |
| adapt | `s.crossover_rate = max(0.0, s.crossover_rate - s.adapt_step * 0.05)` | 0.0639 | 0.0707 | **0.0707** |
| local_search | `step = 0.5 * (s.ub - s.lb)` | 0.757 | 0.5 | **0.5** |
| run | `s.crossover_rate = s.initial_crossover_rate = 0.9` | 1.19 | 0.9 | 1.19 |
| run | `s.adapt_step = 0.05` | 0.0479 | 0.0362 | 0.0479 |
| run | `s.population_size = max(20, 5 * s.dim)` | 24 | 20 | 24 |
| run | `s.population_size = max(20, 5 * s.dim)` | 6 | 5 | 6 |
| run | `if s.generation % 5 == 0:` | 8 | 11 | 8 |
| run | `if s.restart_counter >= 3 or (s.generation % 200 == 0 and s.improvement_counter < 2):` | 123 | 260 | 123 |

In the difference move, two other configurations differ in twelve parameters. For example, the last constant of the rule that lowers the crossover rate is 1.98 times as large in the better one as in the worse one. The move raises that ratio to the power $r = 0.95$ and multiplies the constant of the parent by it, which goes from 0.05 to 0.0957. The other eleven move in the same way and with the same power. In other words, the direction comes from what the swarm had already accepted.

**Table S6:** A difference move with $r = 0.95$. The ratio is that of the better configuration to the worse one, and the parameter is on yellow.

| Component | Line, as the model wrote it | Worse | Better | Ratio | Parent | New |
|---|---|---|---|---|---|---|
| mutation | `top_count = max(1, pop_size // 10)` | 14 | 10 | 0.71 | 8 | **6** |
| adapt | `if improvement_rate > 0.4:` | 0.336 | 0.4 | 1.19 | 0.716 | **0.846** |
| adapt | `s.mutation_factor = min(1.0, s.mutation_factor * (1 + s.adapt_step * 0.3))` | 1.75 | 1 | 0.57 | 1 | **0.587** |
| adapt | `s.adapt_step = min(0.5, s.adapt_step * (1 + 0.0001))` | 0.00015 | 0.0001 | 0.67 | 0.0001 | **6.8e-05** |
| adapt | `s.crossover_rate = max(0.0, s.crossover_rate - s.adapt_step * 0.05)` | 0.0253 | 0.05 | 1.98 | 0.05 | **0.0957** |
| adapt | `s.mutation_factor = max(0.1, s.mutation_factor * (1 - s.adapt_step * 0.3))` | 0.197 | 0.3 | 1.52 | 0.3 | **0.448** |
| adapt | `s.mutation_factor = min(1.0, s.mutation_factor * (1 + s.adapt_step * 0.3))` | 0.379 | 0.206 | 0.54 | 0.3 | **0.168** |
| local_search | `step *= 0.7` | 0.47 | 0.7 | 1.49 | 0.7 | **1.02** |
| run | `s.crossover_rate = s.initial_crossover_rate = 0.9` | 0.763 | 0.9 | 1.18 | 1.02 | **1.19** |
| run | `s.adapt_step = 0.05` | 0.029 | 0.0323 | 1.11 | 0.0432 | **0.0479** |
| run | `s.population_size = max(20, 5 * s.dim)` | 5 | 6 | 1.20 | 5 | **6** |
| run | `if s.restart_counter >= 3 or (s.generation % 200 == 0 and s.improvement_counter < 2):` | 200 | 127 | 0.64 | 189 | **123** |

### S3.6 Compare: the algorithm returned

The final comparison began with 272 configurations and took 156 seconds. Table S7 follows it. The best configurations of the 68 algorithms leave in the first round, and those of the time apart by the fourth. From then on, all come from the common record.

The highest mean falls from 0.628 on one instance to 0.577 on 256. Part of the first value is luck, as in the highest of any 272 noisy scores. In fact, the configuration that had 0.628 has a mean of 0.570 on its first eight instances, and is left out there. This is why no result of the search is returned without this comparison.

**Table S7:** The rounds of the final comparison. The configurations come from three groups, whose shares the bar shows: the best of each algorithm, others from the time apart, and the common record. The mean score is that of the highest configuration and that of the last one that goes on.

| | | | | Come from | | | Mean score | |
|---|---|---|---|---|---|---|---|---|
| Round | Configurations | Instances | | best of each | others apart | common record | highest | last to go on |
| 1 | 272 | 1 | 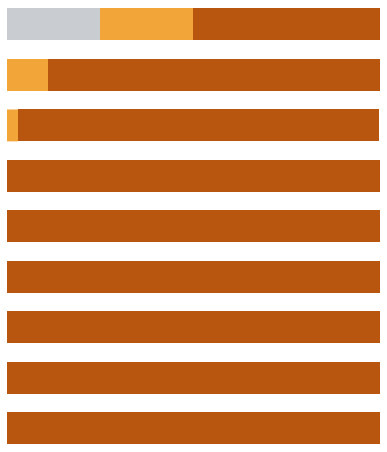 | 68 | 68 | 136 | 0.628 | 0.534 |
| 2 | 136 | 2 | | 0 | 15 | 121 | 0.602 | 0.561 |
| 3 | 68 | 4 | | 0 | 2 | 66 | 0.592 | 0.572 |
| 4 | 34 | 8 | | 0 | 0 | 34 | 0.595 | 0.578 |
| 5 | 17 | 16 | | 0 | 0 | 17 | 0.590 | 0.576 |
| 6 | 9 | 32 | | 0 | 0 | 9 | 0.584 | 0.577 |
| 7 | 5 | 64 | | 0 | 0 | 5 | 0.581 | 0.575 |
| 8 | 3 | 128 | | 0 | 0 | 3 | 0.578 | 0.575 |
| 9 | 2 | 256 | | 0 | 0 | 2 | 0.577 | 0.577 |

Table S8 gives the 37 parameters of the algorithm returned beside the values that the model wrote. The swarm changed 25 of them, and some changes do more than adjust a value. For example, the share of improved points is never above 1, so with 15 in the place of 0.4 the first branch of `adapt` is never taken: the swarm has switched off a rule of the model. With 153 in the place of 5, the local search runs once in 153 generations. Apart from these values, the code is the one that the model wrote.

**Table S8:** The parameters of algorithm 18, as the model wrote them and as the run returns them. In bold, those that changed. A line with several parameters appears once for each.

| Component | Line, as the model wrote it | Written | Returned |
|---|---|---|---|
| mutation | r1, r2, r3 = random.sample(indices, 3) | 3 | 3 |
| mutation | top_count = max(1, pop_size // **10**) | 10 | **7** |
| adapt | if improvement_rate > **0.4**: | 0.4 | **15** |
| adapt | if **0.1** <= improvement_rate <= 0.4: | 0.1 | **0.135** |
| adapt | if 0.1 <= improvement_rate <= **0.4**: | 0.4 | **0.49** |
| adapt | if s.restart_counter >= 5: | 5 | 5 |
| adapt | s.adapt_step = min(0.5, s.adapt_step * (1 + 0.0001)) | 0.5 | 0.5 |
| adapt | s.mutation_factor = max(**0.1**, s.mutation_factor * (1 - s.adapt_step * 0.3)) | 0.1 | **0.106** |
| adapt | elif improvement_rate < **0.1**: | 0.1 | **0.0224** |
| adapt | s.crossover_rate = min(1.0, s.crossover_rate + s.adapt_step * 0.1) | 1 | 1 |
| adapt | s.population_size = max(10, int(s.population_size * 0.8)) | 10 | 10 |
| adapt | s.adapt_step = min(**0.2**, s.adapt_step * 1.2) | 0.2 | **0.196** |
| adapt | s.mutation_factor = min(**1.0**, s.mutation_factor * (1 + s.adapt_step * 0.3)) | 1 | **0.936** |
| adapt | s.adapt_step = min(0.2, s.adapt_step * **1.2**) | 1.2 | **1.22** |
| adapt | s.adapt_step = min(0.5, s.adapt_step * (1 + **0.0001**)) | 0.0001 | **8.38e-05** |
| adapt | s.crossover_rate = min(1.0, s.crossover_rate + s.adapt_step * **0.1**) | 0.1 | **0.124** |
| adapt | s.crossover_rate = max(0.0, s.crossover_rate - s.adapt_step * **0.05**) | 0.05 | **0.192** |
| adapt | s.population_size = max(10, int(s.population_size * 0.8)) | 0.8 | 0.8 |
| adapt | s.mutation_factor = max(0.1, s.mutation_factor * (1 - s.adapt_step * **0.3**)) | 0.3 | **0.115** |
| adapt | s.mutation_factor = min(1.0, s.mutation_factor * (1 + s.adapt_step * **0.3**)) | 0.3 | **0.721** |
| local_search | local_budget = min(**100**, budget_left // 2) | 100 | **61** |
| local_search | top_k = max(1, pop_size // 20) | 20 | 20 |
| local_search | local_budget = min(100, budget_left // 2) | 2 | 2 |
| local_search | step = **0.5** * (s.ub - s.lb) | 0.5 | **3.54** |
| local_search | step *= **0.7** | 0.7 | **8.2** |
| local_search | while improved and s.used + dim * 2 < s.budget and (local_budget > 0): | 2 | 2 |
| run | s.mutation_factor = s.initial_mutation_factor = **0.8** | 0.8 | **0.723** |
| run | s.crossover_rate = s.initial_crossover_rate = **0.9** | 0.9 | **2.69** |
| run | s.adapt_step = **0.05** | 0.05 | **0.238** |
| run | s.restart_threshold = **0.05** | 0.05 | **0.0308** |
| run | s.population_size = max(**20**, 5 * s.dim) | 20 | **10** |
| run | s.population_size = max(20, 5 * s.dim) | 5 | 5 |
| run | if s.generation % **5** == 0: | 5 | **153** |
| run | if s.restart_counter >= **3** or (s.generation % 200 == 0 and s.improvement_counter < 2): | 3 | **4** |
| run | if s.restart_counter >= 3 or (s.generation % 200 == 0 and s.improvement_counter < 2): | 2 | 2 |
| run | top = int(0.2 * pop_size) | 0.2 | 0.2 |
| run | if s.restart_counter >= 3 or (s.generation % **200** == 0 and s.improvement_counter < 2): | 200 | **43** |

# S4 The values of the result figures

This section gives the values that the result figures of the paper draw, and the comparisons behind some of its sentences. Most of them are measured on 20 recordings. A recording keeps the answers of the model in one run, with the minute at which each arrives, so SwarmRefine can run again on the same answers. Section S5 tells how the 20 were made. The *model alone* is the answers of the model as written, among which the same final comparison selects one (Section S6.3).

## S4.1 What each piece adds

Table S9 gives the values of Figure 5 of the paper, with a control of Join in the row under it. On these recordings and instances, SwarmRefine with all its pieces scores 0.5452. After Holm's correction, the $p$ value is below 0.0001 for **Change**, **Compare** and **Choose**, 0.014 for **Join** and 0.16 for **Repair**.

**Table S9:** Final score with each piece minus without it. Each line draws the interval around the mean, on one scale; the dot is full where a statistical test shows the difference.

| Piece, *without it* | Recordings | Difference | | 95 % interval | Recordings higher |
|---|---|---|---|---|---|
| Repair<br>*what does not run is left out* | 20 | +0.0103 | 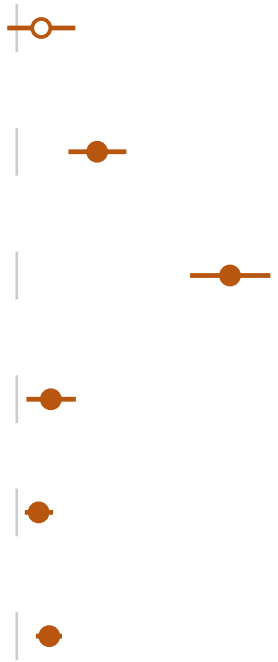 | −0.0040 to +0.0245 | 15 |
| Choose<br>*drawn with equal chance* | 20 | +0.0336 | | +0.0215 to +0.0457 | 19 |
| Change<br>*the algorithms stay as written* | 20 | +0.0892 | | +0.0724 to +0.1061 | 20 |
| Join<br>*apart until the end* | 20 | +0.0143 | | +0.0039 to +0.0246 | 15 |
| Join from all the agents<br>*Join from one agent* | 20 | +0.0092 | | +0.0033 to +0.0152 | 16 |
| Compare<br>*the best estimate is returned* | 20 | +0.0136 | | +0.0081 to +0.0190 | 18 |

Difference: mean of the final score with the piece minus the score without it, on the same 20 recordings. Recordings higher: those in which the score with the piece is higher. The test shows the gains of Choose, Change, Join and Compare. It does not show that of Repair. Change is measured on SwarmRefine without Join. The rows cannot be added up. Under Join, a control, which is not a sixth piece: Join with the configurations of all the agents minus Join with those of one agent only, the one with the best estimate; it is a test of its own, at 0.01, and its exact $p$ is 0.004.

Table S10 compares the pieces with one another. **Change** is measured there against the whole system, as the other pieces are, and its difference is again the largest. After it, the score falls most without **Choose**. Each interval of Tables S9, S10 and S12 is Student's $t$ over the recordings.

**Table S10:** The pieces and the numbers of agents compared with one another, on the 20 recordings. Each line draws the interval around the mean, on one scale; an open dot is a difference without a statistical test.

| Difference | | Mean | 95 % interval | Recordings higher |
|---|---|---|---|---|
| **The pieces** | | | | |
| The whole system minus the one without **Change** | 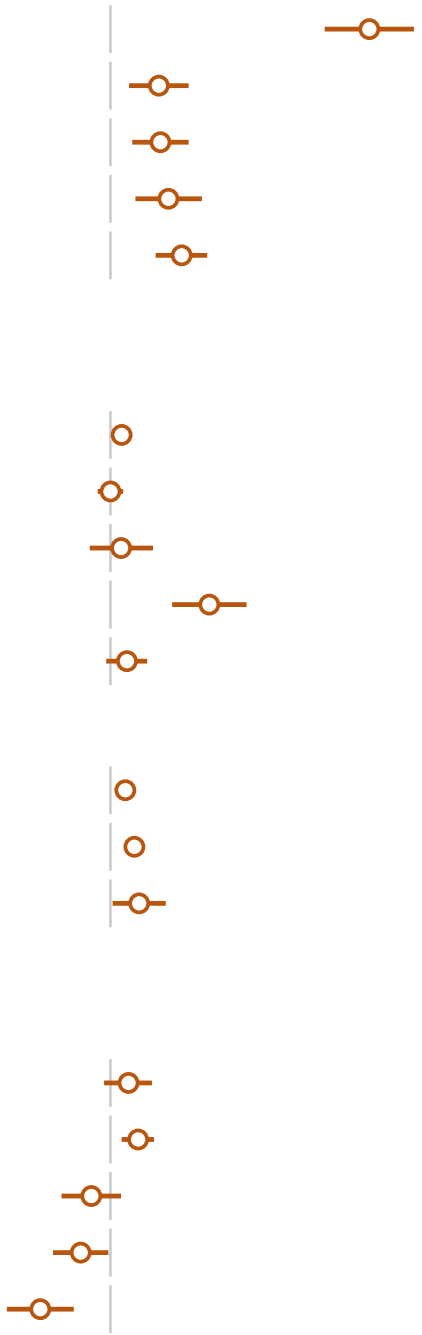 | +0.1035 | +0.0857 to +0.1213 | 20 |
| Without **Join** minus without **Choose** | | +0.0193 | +0.0074 to +0.0313 | |
| Without **Compare** minus without **Choose** | | +0.0200 | +0.0088 to +0.0312 | |
| Without **Repair** minus without **Choose** | | +0.0233 | +0.0101 to +0.0366 | |
| With **Choose** minus without it, leaving out the two recordings in which no change was tested after joining | | +0.0285 | +0.0182 to +0.0388 | |
| **More agents** | | | | |
| Each time the agents double, without **Join** | | +0.0045 | +0.0024 to +0.0067 | 19 |
| 72 agents minus 36, without **Join** | | 0.0000 | −0.0051 to +0.0051 | |
| 72 agents minus 36, with **Join** | | +0.0044 | −0.0082 to +0.0170 | |
| 72 agents minus 3, with **Join** | | +0.0395 | +0.0247 to +0.0544 | 20 |
| 72 agents minus 18, without **Join** | | +0.0066 | −0.0016 to +0.0148 | |
| **What Join adds** | | | | |
| Mean over the six numbers of agents | | +0.0061 | +0.0032 to +0.0090 | 17 |
| Mean over the five from 5 agents on | | +0.0097 | +0.0065 to +0.0130 | 19 |
| At 72 agents, minus what going from 36 to 72 adds without **Join** | | +0.0116 | +0.0009 to +0.0222 | 14 |
| **A smaller swarm with Join minus 72 agents without it** | | | | |
| 36 agents | | +0.0072 | −0.0024 to +0.0167 | 14 |
| 18 agents | | +0.0110 | +0.0046 to +0.0175 | 14 |
| 9 agents | | −0.0076 | −0.0194 to +0.0042 | |
| 5 agents | | −0.0118 | −0.0229 to −0.0007 | |
| 3 agents | | −0.0280 | −0.0413 to −0.0146 | |

Without a piece, the agents also make a different number of tests. The 72 agents test 16,166 changes a run on average, 13,064 without **Choose** and 17,269 without **Join**. Without **Join** they test more in 16 of the 20 recordings, and in 12 of those 16 the score is lower. Without **Choose**, the algorithm, its configuration and the other configuration of a crossover are drawn with equal chance, and in two of the 20 recordings the agents tested no change after joining.

The side with **Compare** has the time of the final comparison in addition to the 39 minutes. In the 20 runs with the model, that comparison took a median of 3.6 minutes and at most 7.1, on 72 processor cores.

**The last four recordings.** Four rules of the design were chosen on the first 16 recordings (Section S5.2), and no choice used the scores of the last four. In these four the score is higher with each piece in every recording. Table S11 gives the means of both groups, which we separated after reading the results.

**Table S11:** Mean difference that each piece makes in the first 16 recordings and in the last four.

| | Repair | Choose | Change | Join | Compare | Control of Join |
|---|---|---|---|---|---|---|
| First 16 recordings | 0.0080 | 0.0281 | 0.0915 | 0.0094 | 0.0112 | 0.0069 |
| Last four | 0.0193 | 0.0557 | 0.0804 | 0.0335 | 0.0232 | 0.0187 |

## S4.2 How many agents

Table S12 gives the values of Figure 6a of the paper at the end of the search. Figure 6b draws two differences with the sign changed. That of the agents that never join is in Table S9, in the row of Join. That of every call made at the start is in Table S19, measured on the recorded answers of the 20 runs compared with LLaMEA.

The answers of the model arrive at the same minute for every number of agents. In the searches stopped at minutes 5 and 10, the time of the final comparison is not counted.

**Table S12:** Final score with each number of agents. Each line draws the interval around the mean, on one scale; the dots are open because these differences were not tested.

| Agents | SwarmRefine | SwarmRefine without Join | Difference | | 95 % interval | Recordings higher |
|---:|---:|---:|---:|---|---:|---:|
| 3 | 0.5041 | 0.5164 | −0.0123 | 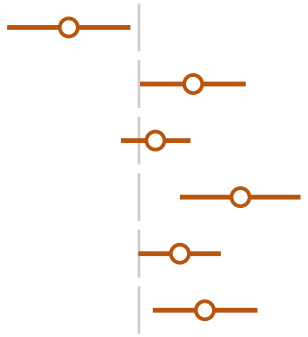 | −0.0230 to −0.0015 | 4 |
| 5 | 0.5203 | 0.5109 | +0.0095 | | +0.0002 to +0.0187 | 13 |
| 9 | 0.5245 | 0.5216 | +0.0029 | | −0.0032 to +0.0090 | 12 |
| 18 | 0.5431 | 0.5255 | +0.0177 | | +0.0071 to +0.0282 | 17 |
| 36 | 0.5393 | 0.5321 | +0.0071 | | −0.0001 to +0.0143 | 12 |
| 72 | 0.5436 | 0.5321 | +0.0115 | | +0.0024 to +0.0207 | 15 |

Mean final score over the 20 recordings with each number of agents. Difference: SwarmRefine minus SwarmRefine without Join, taken before rounding; under zero, the score is lower with Join. Recordings higher: those of the 20 in which SwarmRefine is higher; the two scores are equal in 2 with 3 agents and in 1 with 9. With 72 agents the final algorithms are those of the table of the pieces, scored here on other instances. With the search stopped at minute 5, SwarmRefine scores 0.4158, 0.4291, 0.4405, 0.4389, 0.4498 and 0.4550 with 3, 5, 9, 18, 36 and 72 agents, and at minute 10, 0.4569, 0.4689, 0.4764, 0.4786, 0.4883 and 0.4896.

Three findings come from Tables S10 and S12. First, the score also rises with the number of agents without **Join**, but from 36 to 72 agents it stays the same.

Second, at 72 agents **Join** adds more than going from 36 to 72 agents without it. At 18 agents **Join** adds 0.0177, while going from 18 to 72 agents without it adds 0.0066. With 9 agents, however, it is the other way: **Join** adds 0.0029, and going from 9 to 36 agents without it adds 0.0105.

Third, a smaller swarm with **Join** can have a higher mean than a larger one without it. There are 15 such pairs, and this happens in three of them: 18 agents against 36, 18 against 72 and 36 against 72. In the other twelve the mean is lower with **Join**.

The time left to join depends on the number of agents. In the recordings it is a median of 12 minutes with 72 agents and of 4 with 5. With 3 agents, the selection of one algorithm did not end in time in 13 of the 20 recordings, and those agents never joined. The same happened in one run with 5 agents and in one with 36. Moreover, with **Join** up to twice as many configurations enter the final comparison as without it.

## S4.3 Along the calls

Table S13 gives the values of Figure 4a of the paper, in 5 dimensions. The scores from 10 to 100 calls leave Join out. The final score comes after the last minutes of search and Join, and it is 0.0204 higher than at call 100 (95 % interval 0.0108 to 0.0300).

LLaMEA is not told apart from the model alone at any of the five counts: in Table S14 every interval includes zero.

**Table S14:** LLaMEA minus the model alone by answered calls, means of 20 runs. Each line draws the interval around the mean, on one scale; an open dot is a difference without a statistical test.

| Difference | | Mean | 95 % interval |
|---|---|---:|---:|
| 10 calls | 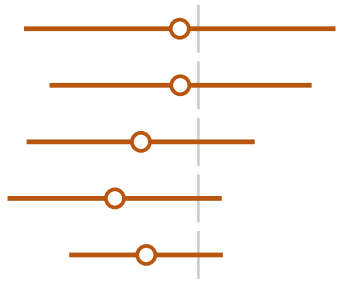 | −0.0066 | −0.0615 to +0.0483 |
| 25 calls | | −0.0063 | −0.0525 to +0.0400 |
| 50 calls | | −0.0203 | −0.0606 to +0.0199 |
| 75 calls | | −0.0295 | −0.0673 to +0.0083 |
| 100 calls | | −0.0184 | −0.0455 to +0.0087 |

**Table S13:** Score by answered calls. Means of 20 runs, 10 for LLaMEA-HPO. Each line draws the interval around the mean, on one scale; the dot is full where a statistical test shows the difference, and the others were not tested.

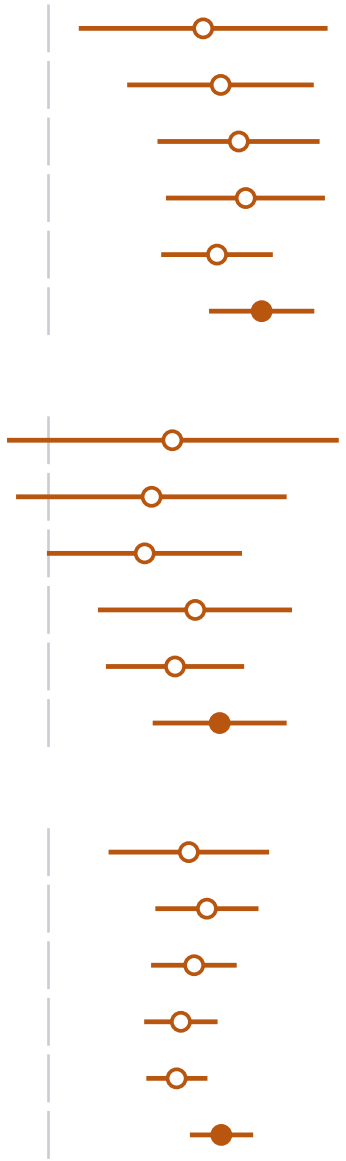

| Calls | SwarmRefine | The other system | Difference | 95 % interval |
|---|---|---|---|---|
| *LLaMEA* | | | | |
| 10 | 0.3908 | 0.3201 | +0.0708 | +0.0139 to +0.1277 |
| 25 | 0.4544 | 0.3757 | +0.0787 | +0.0360 to +0.1214 |
| 50 | 0.4962 | 0.4092 | +0.0870 | +0.0500 to +0.1239 |
| 75 | 0.5170 | 0.4269 | +0.0901 | +0.0538 to +0.1264 |
| 100 | 0.5262 | 0.4491 | +0.0771 | +0.0516 to +0.1027 |
| final | 0.5466 | 0.4491 | +0.0975 | +0.0735 to +0.1215 |
| *LLaMEA-HPO* | | | | |
| 10 | 0.3908 | 0.3340 | +0.0568 | −0.0189 to +0.1326 |
| 25 | 0.4544 | 0.4073 | +0.0472 | −0.0146 to +0.1089 |
| 50 | 0.4962 | 0.4522 | +0.0440 | −0.0005 to +0.0885 |
| 75 | 0.5170 | 0.4499 | +0.0671 | +0.0228 to +0.1113 |
| 100 | 0.5262 | 0.4682 | +0.0580 | +0.0264 to +0.0895 |
| final | 0.5466 | 0.4682 | +0.0783 | +0.0478 to +0.1089 |
| *Model alone* | | | | |
| 10 | 0.3908 | 0.3267 | +0.0642 | +0.0275 to +0.1008 |
| 25 | 0.4544 | 0.3819 | +0.0725 | +0.0490 to +0.0960 |
| 50 | 0.4962 | 0.4295 | +0.0666 | +0.0471 to +0.0862 |
| 75 | 0.5170 | 0.4564 | +0.0606 | +0.0439 to +0.0773 |
| 100 | 0.5262 | 0.4675 | +0.0587 | +0.0448 to +0.0727 |
| final | 0.5466 | 0.4675 | +0.0791 | +0.0646 to +0.0937 |

Mean score; 10 runs of LLaMEA-HPO, 20 of the others. Difference: SwarmRefine minus the other system, taken before rounding. The intervals are Welch’s for LLaMEA and LLaMEA-HPO and those of the differences by run for the model alone, which has the same answers as SwarmRefine. At each count, the score is that of the algorithm that the system would return then, 0 while none runs. The scores of SwarmRefine from 10 to 100 calls are those of a variant without Join; the final comparison made at each count takes on average from 0.83 processor hours a run at 10 calls to 2.67 at 100, which are not in the hours of Table 3. The final score is the one at 100 calls, except for SwarmRefine, which goes on without calls until its time ends.

## S4.4 Who refined the algorithm returned

Figure 6c of the paper counts the agents whose moves led to the algorithm returned. The common record keeps, for each configuration, its parent and the agent that made it. Therefore, the accepted moves that lead to the algorithm returned can be followed back, one by one, to a configuration that an agent brought from its work apart. We did so in the 20 runs with the model, with 72 agents.

In 19 of the 20 runs the algorithm returned comes from the common record, and in the other one from the work apart. In those 19, the chain has a median of 16 moves (2 to 30), made by a median of 14 different agents (2 to 22), and no agent made more than 4 of the moves of one chain. Of the 295 moves that follow another one, 284 build on the move of a different agent.

If the agents took each parent without regard to who made it, the numbers would be about the same: 291 of the 295 moves, and 14.4 different agents in 16 moves. In other words, these numbers describe who did the work. What working together adds to the score is measured by **Join** and its control (Table S9).

A crossover also takes values from a second configuration. When only one earlier configuration holds all of them, we follow its chain too. Then the work of 60 agents is behind the algorithm returned, in the median of the 19 runs (4 to 72). This count is a lower one, since it leaves out the two configurations that give a difference move its step.

## S4.5 What the swarm changes in the final algorithms

We read the code of the 20 algorithms that 72 agents return. Nineteen use a mutation of differential evolution, all but that of run 526. Three hold a covariance matrix: runs 526, 530 and 531, as the recordings are numbered in the code.

In all, the swarm changed 408 of their 858 parameters. Of these, 85 are in a comparison or in the test of an `if`, a `while` or a conditional expression, and only in run 530 is no condition changed. Such a change can switch a rule off. For example, in run 525 a restart check that the model wrote for every 50 iterations is due every 1,069, and a run has at most 332.

## S4.6 The numbers behind the sentences of the paper

The paper tells several results in words. Table S15 gives their numbers in one place, and the other sections give their intervals and tests.

**Table S15:** The numbers of the results that the paper tells in words.

| Result | Figures |
| --- | --- |
| LLaMEA’s algorithms, refined by the swarm | 16 % higher than LLaMEA’s final ones, 15 % with our restart and bounds. The runs of both sides have the same 100 algorithms. |
| 100 combinations of the functions | 72 agents: 14 % higher than LLaMEA, 14 % than LLaMEA-HPO and 7 % than the model alone; above LLaMEA on 97 of the 100. 3 agents: 10 % above LLaMEA. 5 agents: 11 %. |
| 5 agents and 3 agents, in 5 dimensions | 14 % and 12 % higher than LLaMEA. 3 agents against the model alone: 8 %, higher in 20 of 20 runs. |
| 3 agents that never joined | 12 of the 20 runs of Section 4.2 of the paper, and 13 of the 20 recordings. In those runs the gain over the model alone comes from refining apart. |
| Waiting for answers, if the runs with few agents were live | 49 % of the time of 3 agents and 29 % of that of 5, unless one more process did it. |
| Smaller swarms with Join against larger ones without it | With 9 agents or fewer, a larger swarm without Join has the higher mean; 18 and 36 agents with Join have higher means than 72 without it. |
| Means on the 20 recordings | 0.442 with neither Change nor Join, 0.531 with Change, 0.545 with both. |
| When the calls are made at the start | The agents join after about 3 minutes, instead of 27, of the 39 of search. |
| Answers of the model, in 20 runs | 2,000, of which 914 do not pass their first test; Repair recovers 293 of these. |
| Independent runs | 20 of SwarmRefine and of LLaMEA, 10 of LLaMEA-HPO, each of these from 12 to 46 hours by the clock. |
| Tests that fail | More than half of its 24 runs end in an error, or one of them takes more than 20 seconds, or the test takes more than 120. |
| The example of Section 3 of the paper | Call 18 brought 37 parameters. Algorithm 23, repaired, had the second highest first score of 68. One agent tried 18 changes on algorithm 1, 23 on algorithm 11 and 147 on 18. It moved a constant from 0.4 to 0.716, and the score of the test rose from 0.453 to 0.492; the constant ends at 15. The configuration that led the final comparison on one instance, with 0.628, had 0.570 on eight. |

# S5 The setting of the experiments and the rules without a parameter

The paper gives the inputs and the parameters of SwarmRefine, with the reason for each value. Table S16 adds the setting of the experiments and the limits that keep a run going.

**Table S16:** The setting of the experiments, and the limits that stop a run, a test or a repair.

| | Value | Why this value |
| --- | --- | --- |
| **Budget of a run** | | |
| $N$, agents | 3 to 72 | A node has 80 cores: 72 for the agents and 8 for the model. The smaller swarms are each about half of the next. |
| $B$, calls | 100 | That of LLaMEA [5]. |
| $T$, time | 39 min | An input. 39 minutes is what a job of one hour left to the search, after loading the model and keeping eight minutes for the end; all runs have the same. |
| **Task and scoring** | | |
| Functions, dimension, evaluations | 24, 5, 10,000 (20 dimensions in one experiment) | Those of LLaMEA, and so are the limits of the AOCC, $10^{-8}$ and $10^2$. |
| Instances and seeds | 25 and 3 | LLaMEA’s paper scores its final algorithms on 5 instances, with 5 runs on each; we use more, to lower the noise. |
| Recordings | 20 | A budget. The five pieces are compared on the same 20. |
| **Limits that keep a run going** | | |
| Time of a run | 20 s | It stopped 32 of the 2,000 answers in the 20 runs with the model at their first test. LLaMEA’s limit leaves 22 s to a run. |
| Time of a test | 120 s | It stopped 1 more in the 20 runs with the model. |
| Runs that may fail in a test | half | Of the 2,000 answers of the 20 runs with the model, 1,676 completed the 24 runs of their first test. Of these, 988 had no run in error and 541 had all 24 in error. Of the other 147, 98 passed and 49 did not. |
| Tokens of an answer | 16,384 | None of the 2,000 answers in the 20 runs with the model reached it; the longest had 8,798 tokens. |
| Time of a repair | that of the answer | A repair lasts no longer than the call did; in the 20 runs with the model this stopped 385 of 855. |

## S5.1 The recordings

The 20 recordings hold the answers of 20 runs of SwarmRefine with the model, other than the 20 runs compared with LLaMEA. SwarmRefine was developed on other recordings, and the measurements made then are not reported here.

One rule was different when these recordings were made. An algorithm whose first start used fewer than 200 evaluations was not started again, so one that raised an error that early failed its first test and went to Repair. With the rule of this paper it starts again and can pass. Repair recovered 500 of the 2,000 answers in the recordings, and 293 of the 2,000 in the runs compared with LLaMEA, between 8 and 22 in each run. In the runs compared with LLaMEA, the other 621 answers that failed were discarded.

Therefore, we tested the 1,374 algorithms of the recordings again with the rule of this paper. Of them, 259 have a new first score: 255 rise and 4 fall, by 0.0285 on average. For another fifteen we keep the first score of their recording. Fourteen of these do not run with this rule, eight because they are too slow and six because of an error, and the other one reads the clock. An answer that gave no algorithm in its run was not tested again. In every comparison on the recordings, both sides start from the same first scores.

## S5.2 The rules that we compared with others

Four rules were chosen with 72 agents, on the first 16 of the 20 recordings: when the agents join, the variance given to the estimate after a move, the law of the factor of a change, and when an algorithm is started again. Their alternatives were compared in pairs, on instances that no run used. By a rule fixed before the scores, an alternative with one more parameter stays only if a test shows a higher score with it, and none did. Each of the two parameters of the paper was changed with the other at its value.

Two of the alternatives were measured against SwarmRefine as it is, and Table S17 gives them first. The other two were compared before these: joining at a fixed time, at four moments from 4/7 to 13/14 of the time, and a constant added to the variance of the estimate after a move. Neither of these last two gave a higher mean score.

**Table S17:** Each alternative minus SwarmRefine as it is, on the first 16 recordings. The last three $p$ are corrected with Holm's method over the three comparisons, made together. Each line draws the interval around the mean, on one scale; the dot is full where a statistical test shows the difference.

| Difference | Mean | 95 % interval | $p$ |
|---|---|---|---|
| **Alternatives to the rules that were chosen** | | | |
| Factors of a change from 1.19 to 4, small ones more likely | −0.0003 | −0.0133 to +0.0127 | 0.96 |
| No new start for an algorithm whose first one used fewer than 200 evaluations | −0.0005 | −0.0123 to +0.0112 | 0.93 |
| The two rows above together | +0.0110 | −0.0026 to +0.0245 | 0.10 |
| **Other rules** | | | |
| Every call asked for at the start | −0.0288 | −0.0556 to −0.0020 | 0.070 |
| The crossover only, without the difference move | −0.0125 | −0.0222 to −0.0029 | 0.005 |
| A new instance in every test | +0.0032 | −0.0081 to +0.0146 | 0.57 |

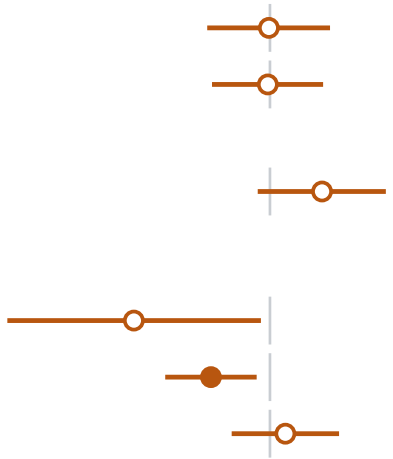

**When the calls are made.** The paper compares two ways to spend the calls: over half of the time left, or all of them at the start. Each answer takes the time that it took in its recording, also when all are asked for at once. We measured this twice, and in both the score is lower with every call at the start. On the first 16 recordings it is 0.0288 lower, with a corrected $p$ of 0.070 (Table S17). On the recorded answers of the 20 runs compared with LLaMEA it is 0.0198 lower, and lower in 15 of the 20 runs, which the test shows (Table S19).

## S5.3 The rules without a parameter

The other rules of SwarmRefine have no value to choose. Where a rule draws among options, it prefers none:

- The instance of a comparison is uniform over the $n$ instances already used for the parent and a new one, which gives $1/(n + 1)$.
- A change moves one parameter of the configuration, and every one has the same chance.
- A crossover and a difference move have equal chance.
- The power of a difference move is drawn uniformly between no move and the whole difference of the two configurations, the range of heuristic crossover [8, 3].
- One test decides an acceptance.
- The two selections keep half of the configurations in each round, as sequential halving does [4].
- The final comparison takes as many other configurations as there are algorithms, and up to as many as these two groups together from the common record.

Of these rules, we compared only two with another one, in Table S17. With the two moves the score is higher than with the crossover alone, and the test shows it. For the instance of a comparison, the test shows no difference between our rule and a new instance in every test.

**What counts as a parameter.** A parameter is a numerical constant of the program that is an integer of 2 or more, or a real number from $10^{-5}$ to $10^{9}$ in absolute value. Constants inside an index are left out, as are those given by

name to an argument `axis`, `ord` or `ddof` of a call. In the 20 recordings of the model’s answers, 53 % of the constants are parameters, while 29 % are 0 or the integer 1 and 15 % are indices or axes.

**How many components.** The request asks for 4 to 8 components. Of the 1,379 algorithms in the 20 runs with the model, 1,302 (94 %) have 4 to 8. These numbers and the limits of a parameter are the same in every experiment, and were not compared with others.

## S5.4 The statistical tests

Table S18 lists the tests of the paper and of this material, all of them two-sided. The tests and their levels were fixed before the scores were read. Holm’s method corrects the tests of a row where the table says so; there is no correction from one row to another.

When the two sides share their recording or their run, the differences are taken one by one. Their mean is then compared with the means that all the changes of their signs give, which is an exact permutation test. When the two sides do not share them, Welch’s test and a permutation test compare the means of the runs, and the larger $p$ is kept.

**Table S18:** The statistical tests. The unit is the recording in the first six rows and in the last, and the run in the others.

| Difference | Tests | Units | Level |
| --- | ---: | --- | --- |
| SwarmRefine against itself without each of five pieces | 5 | 20, paired | 0.05, Holm |
| Join against a common record that starts from one agent | 1 | 20, paired | 0.01; the rest of 0.05 was kept for a second measurement, which was not needed |
| All calls asked for at the start, no difference move, and a new instance in every test | 3 | 16, paired | 0.05, Holm |
| The law of the factor of a change, the rule for starting an algorithm again, and the two together | 3 | 16, paired | 0.05 each |
| The slope of the score on $\log_2$ of the agents, from 3 to 72 | 1 | 20, paired | 0.05 |
| All calls asked for at the start, on other recordings (mean scores 0.5175, and 0.5373 with the calls spread) | 1 | 20, paired | 0.05 |
| SwarmRefine against LLaMEA, LLaMEA’s algorithms with our restart and bounds, LLaMEA-HPO and the model alone; 5 and 3 agents against LLaMEA | 6 | 20 and 20; 10 of LLaMEA-HPO; paired with the model alone | 0.05, Holm |
| SwarmRefine against LLaMEA in 10 and in 20 dimensions | 2 | 20 and 20 | 0.025 each, only if the first test of the row above shows a difference |
| SwarmRefine against LLaMEA on 100 combinations of the functions | 1 | 20 and 20 | 0.025 |
| SwarmRefine against the model alone and against LLaMEA-HPO on the same combinations | 2 | paired; 20 and 10 | 0.05, Holm, only if the test of the row above shows a difference |
| LLaMEA’s algorithms refined by the swarm, against LLaMEA’s final one and against the same algorithm with the values of the model | 2 | 20, paired | 0.05, the second only if the first shows a difference |
| The swarm on LLaMEA’s algorithms against the swarm on its own | 1 | 20 and 20 | 0.05 |
| The swarm that refines in 20 dimensions against the one that refines in 5, and its final algorithms against the same with the values of the model, scored in 20 | 2 | 20, paired | 0.05, the second only if the first shows a difference |

**The six main tests.** These compare the systems in 5 dimensions, and their unit is the run. SwarmRefine with 72 agents is tested against LLaMEA, against LLaMEA’s algorithms with our restart and bounds, against LLaMEA-HPO and against the model alone, and SwarmRefine with 5 and with 3 agents against LLaMEA. The first one is the main test. The permutation test is exact, over every way to share the runs between the two systems. The model alone has the same answers as SwarmRefine, so its 20 differences are taken run by run, also with an exact permutation test. A

difference is called shown if the $p$ value corrected over the six is under 0.05. The tuned CMA-ES is a single algorithm and has no test.

**The main differences.** Table S19 collects them, a row for each with its mean, its 95 % interval and, where Table S18 has a test for it, its $p$. The others are given in the text.

**Table S19:** Main differences of the paper. A positive mean says that the first side scores higher. Six of the $p$ are corrected with Holm’s method: those of SwarmRefine against LLaMEA in 5 dimensions, against LLaMEA-HPO, against LLaMEA with our restart and bounds and against the model alone, and those of 5 and of 3 agents against LLaMEA. A dash marks a difference without a test. Each line draws the interval around the mean, on one scale; the dot is full where a statistical test shows the difference.

| Difference | | Mean | 95 % interval | $p$ |
| --- | --- | --- | --- | --- |
| SwarmRefine minus LLaMEA, 5 dimensions | 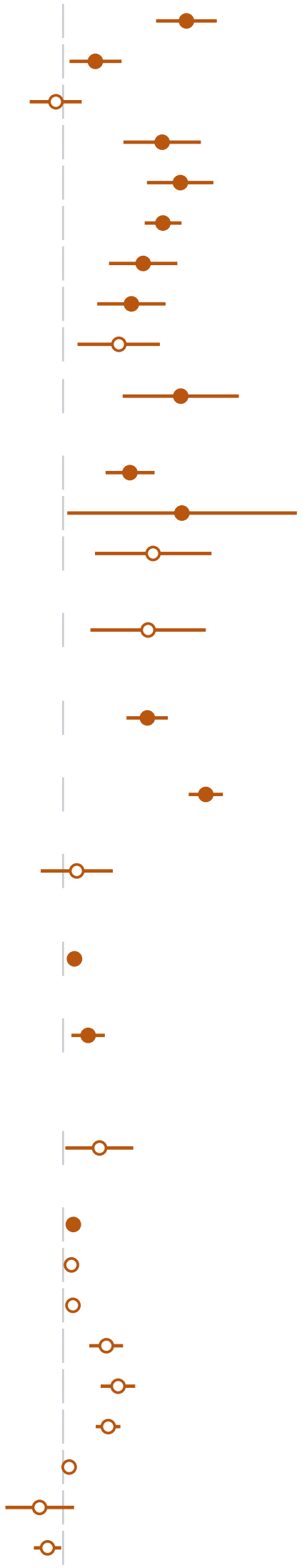 | +0.0975 | +0.0735 to +0.1215 | $< 0.001$ |
| SwarmRefine minus LLaMEA, 10 dimensions | | +0.0257 | +0.0052 to +0.0462 | 0.016 |
| SwarmRefine minus LLaMEA, 20 dimensions | | −0.0057 | −0.0262 to +0.0148 | 0.58 |
| SwarmRefine minus LLaMEA-HPO | | +0.0783 | +0.0478 to +0.1089 | $< 0.001$ |
| SwarmRefine minus LLaMEA with our restart and bounds | | +0.0927 | +0.0664 to +0.1190 | $< 0.001$ |
| SwarmRefine minus the model alone | | +0.0791 | +0.0646 to +0.0937 | $< 0.001$ |
| SwarmRefine with 5 agents minus LLaMEA | | +0.0633 | +0.0363 to +0.0903 | $< 0.001$ |
| SwarmRefine with 3 agents minus LLaMEA | | +0.0540 | +0.0271 to +0.0810 | $< 0.001$ |
| SwarmRefine with 5 agents minus LLaMEA-HPO | | +0.0442 | +0.0116 to +0.0767 | – |
| SwarmRefine minus LLaMEA, 100 combinations of the functions | | +0.0931 | +0.0472 to +0.1390 | $< 0.001$ |
| SwarmRefine minus the model alone, the same combinations | | +0.0530 | +0.0336 to +0.0725 | $< 0.001$ |
| SwarmRefine minus LLaMEA-HPO, the same combinations | | +0.0941 | +0.0033 to +0.1849 | 0.044 |
| SwarmRefine with 5 agents minus LLaMEA, the same combinations | | +0.0713 | +0.0253 to +0.1174 | – |
| SwarmRefine with 3 agents minus LLaMEA, the same combinations | | +0.0674 | +0.0218 to +0.1130 | – |
| The swarm on LLaMEA’s algorithms minus LLaMEA’s final algorithm, both inside the code of the swarm | | +0.0666 | +0.0502 to +0.0830 | $< 0.001$ |
| The swarm that refines in 20 dimensions minus the one that refines in 5, scored in 20 | | +0.1130 | +0.0995 to +0.1265 | $< 0.001$ |
| The algorithms as written, without the swarm: ours minus LLaMEA’s | | +0.0109 | −0.0176 to +0.0395 | – |
| **Join** minus the same with a common record that starts from one agent | | +0.0092 | +0.0033 to +0.0152 | 0.004 |
| Calls spread over half of the time left minus every call asked for at the start, on the answers of the runs compared with LLaMEA | | +0.0198 | +0.0066 to +0.0330 | 0.006 |
| The same, first measurement on 16 recordings, corrected over three comparisons | | +0.0288 | +0.0020 to +0.0556 | 0.070 |
| Rise of the score each time the agents double, at 39 minutes | | +0.0083 | +0.0058 to +0.0108 | $< 0.001$ |
| The same, search stopped at minute 10 | | +0.0068 | +0.0038 to +0.0098 | – |
| The same, search stopped at minute 5 | | +0.0078 | +0.0048 to +0.0107 | – |
| SwarmRefine with 72 agents minus with 5 | | +0.0342 | +0.0209 to +0.0475 | – |
| SwarmRefine with 72 agents minus with 3 | | +0.0435 | +0.0298 to +0.0571 | – |
| SwarmRefine with 3 agents minus the model alone | | +0.0357 | +0.0259 to +0.0454 | – |
| LLaMEA with our restart and bounds minus LLaMEA | | +0.0048 | +0.0005 to +0.0090 | – |
| LLaMEA minus the model alone | | −0.0184 | −0.0455 to +0.0087 | – |
| 3 agents with **Join** minus without | | −0.0123 | −0.0230 to −0.0015 | – |

**The differences without a test.** A difference given without a $p$ has an interval and no test. The main ones are these:

- On the recordings: **Change** against the whole system; the pieces against one another; **Choose** without two of

the recordings; Join at each number of agents; a smaller swarm with **Join** against a larger one without it; the rise with the number of agents without Join and at minutes 5 and 10; and the two models.

- Between systems: 72 agents against 5 and 3; SwarmRefine with 3 agents against the model alone; SwarmRefine with 5 and with 3 agents against LLaMEA-HPO, and against LLaMEA on the 100 combinations; LLaMEA against the model alone; LLaMEA-HPO against LLaMEA; LLaMEA with and without our restart and bounds; the scores by answered calls; the tuned CMA-ES; and the comparison by function.
- On the algorithms and their source: the two sources of algorithms without the swarm; what the swarm adds to each and over both; the source over both columns; LLaMEA’s algorithms with the swarm against ours without it; and the algorithms of a run of LLaMEA and of the model alone, their mean and the cost of being alike.
- In other dimensions: the final algorithms with the values of the model in 5, 10 and 20 dimensions, and the algorithms refined in 20 dimensions against LLaMEA’s.

We computed some of them after the scores were known: all those of Table S10 but the rise each time the agents double; the other pairs of a smaller swarm with **Join** and a larger one without it; SwarmRefine with 3 agents against the model alone, and with 5 and 3 against LLaMEA-HPO; SwarmRefine with 5 and 3 agents against LLaMEA on the 100 combinations; several runs in the hours of one; the final comparison alone on LLaMEA’s algorithms; the second, third and last rows of Table S26; the algorithms of a run of LLaMEA and of the model alone; and, after the result in 20 dimensions, the final algorithms with the values of the model. The counts of Sections S4.4 and S4.5 were made then too.

# S6 The comparison with LLaMEA

This section begins with how each system was run and scored. Then it gives what each one spends, what the swarm adds to LLaMEA’s algorithms, and the scores in other dimensions and by function.

## S6.1 The systems and the machines

**LLaMEA.** We use its version 1.7.1, commit `ad55d36`, with its code unchanged; we wrote the function that scores its algorithms, with its AOCC code. LLaMEA keeps one algorithm, asks the model for a change of it and puts the new one in its place if it scores higher. In its loop it scores each algorithm on 3 instances of each function with 3 seeds, as in its paper. Its task text is that of its BBOB example with one sentence added, on the modules that may be imported. In both systems an array that an algorithm creates without values holds zeros, so that a score does not depend on what the memory held before.

**The model.** Qwen3-Coder-Next is an open model for writing code, which others can run too, and we use it without compression. Neither system sends sampling values, so both get those of the model: temperature 1.0, top-$p$ 0.95 and top-$k$ 40. The server is vLLM 0.21.0 with 32,768 tokens of context.

**The machines.** The experiments reported here ran on the supercomputer MareNostrum 5. The runs with the model use nodes with two Intel Xeon Platinum 8460Y+ processors (80 cores), 512 GB of memory and four NVIDIA H100 of 64 GB. The four GPUs of a node serve the model to one run of SwarmRefine, to five of LLaMEA or to ten of LLaMEA-HPO. The runs on recorded answers and the scoring use nodes with two Intel Xeon Platinum 8480+ (112 cores) and 256 GB, one run of 72 agents a node. The programs run with Python 3.12.13 and NumPy 2.5.5.

**The number of runs.** LLaMEA’s paper makes 5 runs, and we make 20 of SwarmRefine and 20 of LLaMEA. With the spread seen in ten separate runs of each system, 20 runs of each give an interval of about 0.03 to each side of the difference.

**The time limit of LLaMEA.** The limit of 300 seconds for the test of an algorithm is ours; the default of LLaMEA’s code is 3,600. In ten separate runs of LLaMEA it stopped 14 of 1,000 algorithms, and none of the 14 ended when we gave it 3,600 seconds on 4 processes. In the 20 runs of the comparison it stopped 32 of 2,000.

## S6.2 Where the systems differ

Table S20 lists what differs between SwarmRefine, LLaMEA and LLaMEA-HPO, and Section S6.4 gives more on the last one. Each comparison is between whole systems. Of these differences we measured one apart: our restart and bounds add 0.0048 to LLaMEA’s score (Table S19). LLaMEA and LLaMEA-HPO can gain from requests that carry the best algorithm so far and its results, and from calls that last until the end. In contrast, SwarmRefine spends its calls early, and its agents join when the last answer has been tested. In each of the 20 runs with the model all 72 agents joined, the last one between minute 26.3 and minute 28.7 (median 27.4).

**Table S20:** What differs between SwarmRefine, LLaMEA and LLaMEA-HPO.

| | SwarmRefine | LLaMEA | LLaMEA-HPO |
|---|---|---|---|
| Request | Always the same; gives the dimension, the evaluations and how a run is scored; asks for a component that adapts | Carries the best algorithm so far and its score, or its error while no algorithm has run; its first request gives an example; says that the dimension can vary. Later requests are the default ones of its code (version 1.7.1), “Refine the strategy of the selected solution to improve it.”, with the best algorithm only; its paper, in the arXiv version of 2024, prints another, “Either refine or redesign to improve the algorithm”, with the list of the algorithms generated before and their scores | As LLaMEA, and asks for the domain of each parameter. Later requests are those of its authors’ example, “Either refine or redesign to improve the solution (and give it a distinct one-line description).”, with the values that SMAC found and a line for each earlier algorithm scored with the values that the model wrote |
| Answer limit | 16,384 tokens, half of the server’s context | None | None |
| Fails on errors | A test, if more than half of its runs end in an error. An error after which the algorithm starts again and spends its evaluations does not count. Of the 1,086 answers that passed their first test as written, 98 had an error in some run | An algorithm: any of its 216 runs | An algorithm: a first run of 100 evaluations, or any of its 216 final runs. A trial with an error keeps the score of what it had found |
| Restart, bounds | Both, also in the final scoring | Neither | Neither |
| Time limits | 20 s a run, about what LLaMEA’s limit leaves to each of its runs (22 s); 120 s a test | 300 s for 216 runs on 16 processes (our limit; the default is 3,600 s) | 60 s a trial; 4 h to tune an algorithm and 4 h for its 216 final runs (our limits; the default is 3,600 s for the two) |
| Cores of 80 | 72 all the time | Up to 16 while it scores; five runs share a node | Up to 5, one of them for SMAC; ten runs share a node |

SwarmRefine and LLaMEA also differ in the time by the clock. A run of SwarmRefine, on 72 cores, used 43.2 minutes on average (41.1 to 46.5), with the final comparison and without the loading of the model. A run of LLaMEA, which tests each algorithm on 16 processes, used 96.0 minutes (70.2 to 148.7), with five of its runs on one model server and without the wait of the four runs that were continued.

## S6.3 How the algorithms are scored

**What each run returns.** SwarmRefine returns the algorithm that its final comparison selects. LLaMEA and LLaMEA-HPO return the best by their own score. For the model alone, the same final comparison selects among its algorithms as written.

**The final score.** All algorithms are scored by the same program, in 5 dimensions with 10,000 evaluations, on 25 instances with 3 seeds. Differences and intervals are computed before rounding. The tuned CMA-ES is the configuration that LLaMEA's paper reports as CMA-best, and it calls no model.

**The score after $k$ calls.** We score what the system would return then. For LLaMEA and LLaMEA-HPO, it is the best by their own score among their first $k$ algorithms. For the model alone, the final comparison selects among the algorithms of the first $k$ answers. For SwarmRefine, it selects among the configurations that the agents had when answer $k$ arrived, without Join. A call counts when it is answered, and a run in which no algorithm runs yet counts as 0.

**Errors and restarts.** A run of one of LLaMEA's algorithms that stops with an error keeps what it had found; none of the 36,000 runs in 5 dimensions did. In contrast, an algorithm of SwarmRefine starts again with the evaluations left. A run of LLaMEA or of LLaMEA-HPO without an algorithm that runs counts as 0.

Therefore, we score LLaMEA's 20 final algorithms a second time, with the restart and the bounds of SwarmRefine. Each one is placed in the code that runs those of SwarmRefine: points are clipped to the bounds, and an algorithm that returns or fails starts again unless the start that ended made no evaluation. In this second scoring, LLaMEA's algorithms score 0.4538 ($\pm 0.024$, half the width of the 95 % interval). The main comparison is the first one.

**Runs that were continued.** The time limit of their job stopped four of the 20 runs of LLaMEA. They went on from their saved state to their 100 calls, and in each the last call was asked again. In one of them its answer had already arrived; that answer was not used and is not counted.

## S6.4 LLaMEA-HPO

**How we ran it.** We adapted the published example, which does not run with this version of LLaMEA. The loop is that of LLaMEA's code, and the prompts and the SMAC settings are those of the example. The example keeps five algorithms and asks for five new ones at a time; we run the (1+1) form of Algorithm 1 of the LLaMEA-HPO paper. The head of our program lists every change, and these are the main ones:

- As in Algorithm 1, a new algorithm whose score equals that of the best one takes its place.
- As in the code archived with that paper, every later request says which algorithms came without domains for their parameters.
- SMAC tunes each new algorithm with up to 2,000 trials. It runs four trials at a time instead of one.
- A trial is cut after 60 seconds and costs 1. Without a limit, one trial that never ends would stop the run.
- The tuning of an algorithm is cut after four hours instead of one, and its final runs have four hours more.
- When LLaMEA cannot read the domains that the model wrote, two more ways of reading it are tried.

The longer times and the two ways of reading can only favour LLaMEA-HPO. Four trials at a time can favour either system, and the cut at 60 seconds goes against slow configurations. Our time limits stopped 19 of its 1,000 algorithms and 0.7 % of the trials.

The loop archived with that paper departs from its Algorithm 1 in two points, and in both we follow Algorithm 1. In the archived loop, an algorithm that fails can take the place of a best one that runs, and every later request carries the feedback of the first algorithm.

**The result.** SwarmRefine scores higher than LLaMEA-HPO, which the tests show (corrected $p < 0.001$), and it is higher on 21 of the 24 functions. Table S21 gives the difference in several forms. With our restart and bounds, the final algorithms of LLaMEA-HPO score 0.4702. LLaMEA-HPO itself scores 0.0192 higher than LLaMEA, with an interval that includes 0 ($-0.0155$ to 0.0539).

**Table S21:** SwarmRefine minus LLaMEA-HPO in 5 dimensions, with the 95 % interval. A dash: not computed.

| LLaMEA-HPO | 72 agents | 5 agents | 3 agents |
| --- | --- | --- | --- |
| As it returns its algorithms | 0.0783 (0.0478 to 0.1089) | 0.0442 (0.0116 to 0.0767) | 0.0349 (0.0024 to 0.0674) |
| With our restart and bounds | 0.0763 (0.0453 to 0.1074) | — | — |
| The run that lost 11 answers, at the best score of the ten | 0.0756 (0.0430 to 0.1082) | 0.0414 (0.0070 to 0.0759) | 0.0321 (−0.0023 to 0.0666) |
| The run without a seed, at the best score of the ten | 0.0733 | — | — |

**Two runs that could have scored higher.** LLaMEA and LLaMEA-HPO take the first class of an answer as the algorithm, so 34 of the 1,000 of LLaMEA-HPO were lost to a helper class, 11 of them in one run. Moreover, the final algorithm of one of the runs draws from a generator without a seed, so its score can change from one scoring to the next. Table S21 gives what the difference would be if each of these runs had the best score of the ten. In the first case the tests show the difference with 72 agents too.

**Other details of its runs.** One run was cut by the time limit of its job after 97 algorithms and went on from its saved state. The call in progress was asked again, and the processor time of the algorithm being tuned is not counted. Arrays created without values were not filled with zeros, unlike in the runs of the other systems and in the final scoring; 43 of its 1,000 algorithms create such arrays.

**EoH.** EoH is not among the systems that we ran. LLaMEA’s authors compare LLaMEA with it, with GPT-4, five runs of each method and BBOB in 5 dimensions, and place EoH between LLaMEA and random search [5].

## S6.5 The runs with 5 and 3 agents

These runs take the recorded answers of the 20 runs with 72 agents. Each answer comes at the minute at which it arrived, with the first test and the repair that it had there.

In a live run, the agents would also spend time on the calls. In the runs with 72 agents, the agent that makes a call waits for its answer 34.1 seconds a call on average and 56.8 minutes a run (53.7 to 64.9), 2 % of the time of the agents. The first tests and the repairs take 26.9 minutes a run (20.0 to 30.4), 1 % of that time. The same waiting would take 29 % of the time of 5 agents and 49 % of that of 3, and the same tests and repairs 14 % and 23 %. One more process, which only sends the calls and waits, would avoid the waiting.

With 3 agents, in 12 of these 20 runs the selection of one algorithm did not end in time and the agents never joined; in the recordings of Section S4 it was 13 of 20. Even so, SwarmRefine with 3 agents scores higher than the model alone on the same answers in 20 of 20 runs, by 0.0357 (0.0259 to 0.0454).

## S6.6 What each system spends

Table S22 gives what a run of each system spends in its 100 calls. SwarmRefine reads far fewer tokens than LLaMEA, because its request is the same at every call, while that of LLaMEA carries its current algorithm, which the model is asked to change.

**Table S22:** What a run of each system spends. Processor hours: mean, median and range over the runs. Runs of an algorithm on a function, and tokens: means of 20 runs, 10 for LLaMEA-HPO. The signs $\leq$ and $\geq$ mark upper and lower bounds. A dash: not given.

| | Processor hours | | | Runs of an | Tokens | |
|---|---|---|---|---|---|---|
| | mean | median | range | algorithm | read | written |
| SwarmRefine, 72 agents | $\leq$ 51.9 | 51.4 | 49.4 to 55.8 | $\geq$ 577,600 | 57,900 | 301,365 |
| SwarmRefine, 5 agents | $\leq$ 5.7 | 5.6 | 5.0 to 7.2 | $\geq$ 70,480 | the same answers | |
| SwarmRefine, 3 agents | $\leq$ 4.0 | 3.8 | 3.4 to 5.8 | $\geq$ 48,679 | the same answers | |
| LLaMEA-HPO | 61.9 | 37.3 | 15.6 to 143.6 | 129,222 | 352,975 | 326,340 |
| LLaMEA | 3.6 | 3.0 | 1.0 to 15.6 | about 20,368 | 337,455 | 302,880 |
| Model alone | 2.0 | — | — | $\geq$ 7,212 | the same answers | |

The processor hours are counted in a different way for each system:

- SwarmRefine: every core counts from the first configuration to the end of the final comparison, also while it waits, so its hours are upper values. For the runs with 5 and 3 agents we add the first tests and the repairs of their answers, which were made in the runs with 72: 0.45 hours a run on average.
- LLaMEA: we ran the 2,000 algorithms of its 20 runs again, in the same evaluator, on the nodes without GPU, and added the processor seconds of each. Seven of them ended differently from the first time, and 32 reached the limit of 300 seconds. The start of the evaluator’s 16 processes for each algorithm, 1.3 hours a run, is left out. The test that the end of the job cut, in one run, is not counted.
- LLaMEA-HPO: its hours include those of SMAC and the start of its processes. By the clock, one run lasts from 12 to 46 hours.
- The model alone: we count the first tests of the algorithms that run and the final comparison. The wait for the answers is not counted, and the time of the answers that fail was not recorded.

When the swarm refines the 100 algorithms of a LLaMEA run, it adds at most 53.8 processor hours, on average.

## S6.7 Several runs in the hours of one

A run with 72 agents takes about the processor hours of 14 runs of LLaMEA. Table S23 gives what several runs of each system would return if the best of them were picked by the final score itself, which a user does not have. Each value is the exact mean of the highest score among $k$ runs drawn, without replacement, from the runs of that system.

**Table S23:** The best of $k$ separate runs, picked by the final score, in 5 dimensions. Calls and processor hours are those of the $k$ runs together. The row of SwarmRefine with 72 agents is the mean of its 20 runs. The sign $\leq$ marks an upper bound.

| | $k$ | Calls | Hours | Mean of the best | Without the highest run |
|---|---|---|---|---|---|
| SwarmRefine, 72 agents | 1 | 100 | $\leq$ 51.9 | 0.5466 | |
| SwarmRefine, 5 agents | 9 | 900 | $\leq$ 51.3 | 0.5719 | 0.5523 |
| SwarmRefine, 3 agents | 12 | 1,200 | $\leq$ 48.0 | 0.5789 | 0.5502 |
| LLaMEA | 14 | 1,400 | 50.4 | 0.5196 | 0.5072 |
| LLaMEA | 20 | 2,000 | 72.0 | 0.5249 | |
| LLaMEA, with our restart and bounds | 14 | 1,400 | 50.4 | 0.5425 | 0.5219 |
| LLaMEA, with our restart and bounds | 20 | 2,000 | 72.0 | 0.5513 | |
| LLaMEA-HPO | 10 | 1,000 | 619 | 0.5264 | |
| Model alone | 14 | 1,400 | 28.0 | 0.5476 | 0.5010 |
| Model alone | 20 | 2,000 | 40.0 | 0.5675 | |

The best of 12 runs with 3 agents, with 1,200 calls, averages more than any of the others in about these hours. One run with 72 agents averages more than the best of 14 runs of LLaMEA as returned, and it comes level with them if they have our restart and bounds. The best of 14 runs of the model alone also comes level, in about half of those

hours. However, in both cases those 14 runs take 1,400 calls against 100. Therefore, 72 agents are for when calls are scarce and cores are not. Table S24 gives these differences.

**Table S24:** Differences between the values of Table S23. The intervals come from drawing the runs again 4,000 times. Each line draws the interval around the mean, on one scale; an open dot is a difference without a statistical test.

| Difference | | Mean | 95 % interval |
|---|---|---|---|
| **One run with 72 agents minus the best of 14 runs of** | | | |
| LLaMEA | 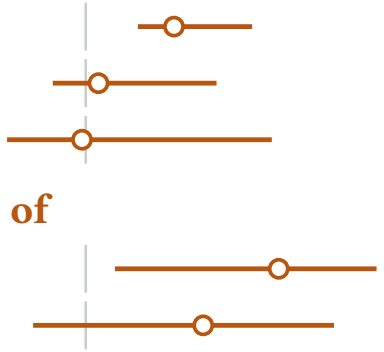 | +0.027 | +0.016 to +0.051 |
| LLaMEA, with our restart and bounds | | +0.004 | −0.010 to +0.040 |
| the model alone | | −0.001 | −0.024 to +0.057 |
| **The best of 12 runs with 3 agents minus the best of 14 runs of** | | | |
| LLaMEA | | +0.059 | +0.009 to +0.089 |
| LLaMEA, with our restart and bounds | | +0.036 | −0.016 to +0.076 |

Three details help to read these tables. First, the highest run of a system carries much of the weight, so the last column of Table S23 leaves it out. Second, LLaMEA’s 3.6 hours leave out the start of its processes. With it, a run takes 4.9 hours, so 10 runs would fit, and the mean of their best is 0.5152. For the model alone 26 runs would fit, and the table goes up to 20, all that we have. Third, all are separate runs of 100 calls. One longer run of LLaMEA is a different experiment, and its mean score is rising between 50, 75 and 100 calls (Table S13).

## S6.8 The source of the algorithms

Table S25 gives the four means of Figure 3 of the paper. The 100 algorithms of a run come from LLaMEA or from the answers to SwarmRefine’s request. Then the final comparison selects one as the model wrote it, or the swarm works on them, with no further call. SwarmRefine works here from recordings of its runs, so its score is not that of the live comparison. The answers to its request, as written, are the model alone of that comparison.

**Table S25:** Final score by the source of the 100 algorithms and by what is done with them. Means of 20 runs; the differences have their 95 % interval and were not tested.

| Source of the algorithms | As written | With the swarm | Difference |
|---|---|---|---|
| LLaMEA’s runs | 0.4565 | 0.5205 | 0.0640 (0.0483 to 0.0797) |
| SwarmRefine’s request | 0.4675 | 0.5385 | 0.0710 (0.0569 to 0.0851) |

As written, the two sources are not told apart, and the swarm raises both. Moreover, LLaMEA’s algorithms with the swarm score higher than ours without it. Table S26 gives these differences, and the interval of the difference between the two gains includes zero.

**Table S26:** Differences between the values of Table S25. Each line draws the interval around the mean, on one scale; an open dot is a difference without a statistical test.

| Difference | | Mean | 95 % interval |
|---|---|---|---|
| SwarmRefine’s request minus LLaMEA’s algorithms, as written | 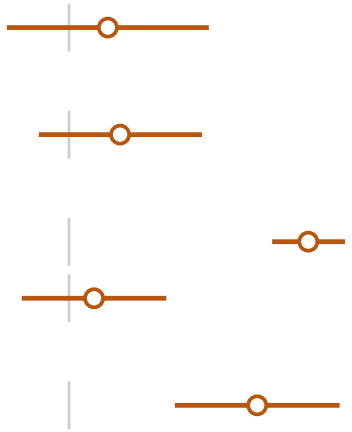 | +0.0109 | −0.0176 to +0.0395 |
| SwarmRefine’s request minus LLaMEA’s algorithms, over both columns | | +0.0144 | −0.0086 to +0.0375 |
| What the swarm adds, over both sources | | +0.0675 | +0.0573 to +0.0778 |
| What it adds to SwarmRefine’s request minus what it adds to LLaMEA’s algorithms | | +0.0070 | −0.0134 to +0.0274 |
| LLaMEA’s algorithms with the swarm minus ours without it | | +0.0531 | +0.0298 to +0.0764 |

## S6.9 LLaMEA’s algorithms in the swarm

**How they enter.** Each run of the swarm received the 100 algorithms of one LLaMEA run, in their order. The $k$-th arrived at the minute at which the $k$-th answer arrived in a run of SwarmRefine with the model. Therefore, the later ones, which come from the best that LLaMEA had, get less time. An algorithm of LLaMEA is a class, and it enters as one component, so a crossover has nothing to exchange and **Join** works with the difference move alone. When one of them ends before its 10,000 evaluations, the swarm starts it again and tells it the evaluations left, as it does with its own.

**Which ones enter.** Of the 2,000 algorithms, 1,508 passed their first test, 1,251 as written and 257 after a repair. Of the 1,044 that LLaMEA had scored, 50 did not enter, the final one of a run among them. Twelve use a name or an import that we do not allow, 11 are too slow for our time limits, and 27 raise an error, 26 of them only when they are started again, which LLaMEA’s evaluation does not do. This goes against LLaMEA’s side.

**The result.** The algorithm that the swarm returns scores higher than LLaMEA’s final one in 20 of 20 runs. Table S27 gives the difference for three forms of LLaMEA’s algorithm: as LLaMEA returns it; with our restart and bounds, told 10,000 evaluations at each start; and inside the code that the swarm runs, where a restart is told the evaluations left. The first form is that of the 16 % of the paper, and the second gives 15 %. Each of the three has $p < 0.001$, and the largest $p$ counts. Little of this comes from the final comparison alone, as the last column shows.

**Table S27:** The algorithm selected from LLaMEA’s 100 minus LLaMEA’s final one, with the 95 % interval. A dash: not computed.

| LLaMEA’s final algorithm | Refined by the swarm | Final comparison alone, as written |
| --- | --- | --- |
| As LLaMEA returns it | 0.0715 (0.0563 to 0.0867) | 0.0075 (0.0004 to 0.0146) |
| With our restart and bounds | 0.0667 (0.0505 to 0.0830) | 0.0027 ($-0.0030$ to 0.0084) |
| Inside the code of the swarm | 0.0666 (0.0502 to 0.0830) | – |

The final algorithm of LLaMEA entered the swarm in 19 of the 20 runs, and it was the one returned, with other values, in 7. In 3 of the 20 runs the algorithm returned is one that did not run as LLaMEA wrote it and entered repaired.

**What the values add.** The values that the agents found add 0.0791 to LLaMEA’s algorithms that the swarm returns (95 % interval 0.0544 to 0.1039, in 20 of 20 runs; $p < 0.001$), and the test shows it. However, these algorithms were selected with the values found, so this is not what the swarm adds to a run: that is the 0.0640 of Table S25.

**Against our own algorithms.** The algorithms of LLaMEA refined by the swarm score 0.0179 lower than those of SwarmRefine on its own answers (95 % interval from 0.0393 lower to 0.0034 higher; $p = 0.098$), and the test does not show a difference.

## S6.10 LLaMEA and the model alone

The algorithms of LLaMEA score higher on average than those of the model alone. However, those of one run are more alike, and the best of a run ends level with the best of the model alone. Table S28 gives both systems side by side.

**How we compared them.** The (1+1) loop of LLaMEA starts each algorithm from the best one so far, the model alone does not, and only the best algorithm of a run counts. We took the algorithms that run as written in the 20 runs of each system, with one test of each on the 24 functions, one instance each, in the same evaluator and with our restart and bounds.

**Table S28:** The algorithms of a run of LLaMEA and of the model alone, means of 20 runs. Dealt again: the same algorithms shared at random among the 20 runs of their system.

| | LLaMEA | Model alone |
|---|---:|---:|
| Algorithms that run as written, per run | 62.6 | 54.3 |
| Mean score of the algorithms of a run | 0.2445 | 0.2112 |
| Best score of a run | 0.4703 | 0.4768 |
| Best score of a run, dealt again | 0.5018 | 0.4793 |
| Cost of being alike (dealt again minus as run) | 0.0316 | 0.0025 |
| 95 % interval | 0.0095 to 0.0536 | −0.0078 to 0.0128 |
| Lines shared by two algorithms of one run (%) | 26.7 | 6.2 |
| Lines shared by two algorithms of two runs (%) | 9.5 | 6.2 |

The scores are those of one test, not final scores. The intervals are jackknife intervals over the runs.

Two algorithms are alike here by the lines that they share. We take the distinct lines of the shorter one, without comments, imports and lines of at most eight characters, and count the share of them that the other also holds. To see what likeness costs, we dealt the same algorithms again at random among the 20 runs of their system, each run receiving as many as it had. The cost is the exact mean of the best of a run over all such deals minus that of the runs as they were.

**What we found.** The algorithms of LLaMEA score 0.0333 higher on average (95 % interval 0.0147 to 0.0520), and the best of a run loses 0.0316 to likeness. The other single test of each algorithm, made when it entered its run, gives similar values: LLaMEA’s mean is 0.0381 higher (0.0185 to 0.0577), and the cost is 0.0365 (0.0148 to 0.0581), against 0.0040 (−0.0083 to 0.0163) for the model alone.

**The setting of this comparison.** These values are for the (1+1) form of LLaMEA, the default request of its code, this model and 100 calls. The two systems also send different requests, so the higher mean can come from the loop and from the request. The default request, which is the one that we ran, asks only to refine the algorithm, while the one that LLaMEA’s paper prints also lets the model redesign it. Of the two (1+1) variants of a later study by LLaMEA’s authors, the better one, which we did not run, also asks for an algorithm different from those before [6].

### S6.11 Two models

The swarm raises the score in the six recordings of each of two models, and it adds more to the smaller one. Table S29 gives the final score before and after the swarm works on their answers, and Table S30 compares them. As written, the repaired algorithms are left out, as in the model alone.

**Table S29:** Final score in 5 dimensions with two models. Means of six recordings of each; the differences have their 95 % interval and were not tested.

| Model | As written | With the swarm | Difference |
|---|:---:|:---:|:---:|
| Qwen3-Coder-Next | 0.4359 | 0.5456 | 0.1097 (0.0834 to 0.1361) |
| Kimi K2.5 | 0.5867 | 0.6199 | 0.0332 (0.0222 to 0.0442) |

**Table S30:** The two models compared with each other, on six recordings of each. Each line draws the interval around the mean, on one scale; an open dot is a difference without a statistical test.

| Difference | | Mean | 95 % interval |
|---|---|---:|---:|
| What the swarm adds with Qwen3-Coder-Next minus with Kimi K2.5 | 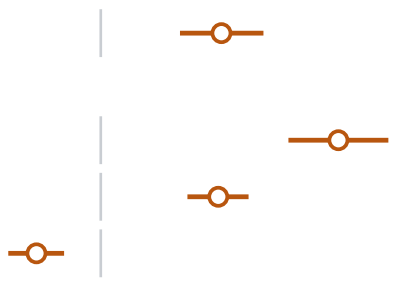 | +0.0765 | +0.0500 to +0.1030 |
| Kimi K2.5 minus Qwen3-Coder-Next, as written | | +0.1508 | +0.1190 to +0.1826 |
| Kimi K2.5 minus Qwen3-Coder-Next, with the swarm | | +0.0743 | +0.0548 to +0.0938 |
| Qwen3-Coder-Next with the swarm minus Kimi K2.5 as written | | −0.0411 | −0.0588 to −0.0234 |

Each recording has 49 to 58 answers, and we also used them while designing SwarmRefine. The scores are on instances that no run used. Two models do not show what the difference between them depends on. The tuned CMA-ES was not scored on these instances. It has 0.6483 on those of Table 3 of the paper and 0.6618 on another set of 25 instances and 3 seeds (60,101 to 60,125, seeds 400 to 402).

## S6.12 Other dimensions

**The algorithms designed in 5 dimensions.** Table S31 gives the scores of the final algorithms in 10 and 20 dimensions, with the same 10,000 evaluations as in 5. One of LLaMEA's 20 final algorithms does not run in 20 dimensions, because it takes one number for each dimension from a list of 15. It counts as 0. Without it, LLaMEA's mean in 20 dimensions is 0.1030, and the difference is $-0.0109$ (95 % interval $-0.0290$ to 0.0072), which the test does not show either.

**Table S31:** Scores in 10 and 20 dimensions, means of 20 runs. The last two columns, on other instances and with the swarm on recorded answers: the score, and what the values that the agents found add to those of the model. In bold, what a statistical test shows: in 10 D, SwarmRefine above LLaMEA; in 20 D, the algorithms refined there above those refined in 5 D, and the values found above those of the model.

| | 10 D | 20 D | 20 D, other instances | Values found add |
|---|---|---|---|---|
| SwarmRefine, refined in 5 D | **0.2333** | 0.0921 | 0.0876 | $-0.0040$ |
| SwarmRefine, refined in 20 D | – | – | **0.2007** | **0.0509** |
| LLaMEA, designed in 5 D | 0.2076 | 0.0978 | 0.0976 | – |

**Where the difference with LLaMEA comes from.** We scored the final algorithms of SwarmRefine again with the parameter values that the model wrote. Table S32 shows that the values found by the agents in 5 dimensions add much there and less in 10. In 20, the interval of what they add includes 0. With the values of the model, the interval of the difference with LLaMEA includes 0 in the three.

**Table S32:** The final algorithms of SwarmRefine with the values found in 5 dimensions and with those that the model wrote. Differences with their 95 % interval.

| | 5 D | 10 D | 20 D |
|---|---|---|---|
| What the values found add | 0.1081 (0.0796 to 0.1366) | 0.0447 (0.0265 to 0.0629) | 0.0047 ($-0.0110$ to 0.0204) |
| Runs of 20 that are higher | 20 | 17 | 13 |
| With the values of the model, minus LLaMEA | $-0.0106$ ($-0.0479$ to 0.0268) | $-0.0190$ ($-0.0447$ to 0.0067) | $-0.0104$ ($-0.0319$ to 0.0110) |

Two remarks help to read this table. These algorithms were selected with the values found, so 0.1081 is not what the swarm adds to a run: that is the 0.0791 of SwarmRefine over the model alone (Table S19). In 20 dimensions, 11 of the 24 functions score below 0.05 with the three, so there is less room for a difference. The other possible reason, that the values found in 5 dimensions fit only 5, is what the next experiment looks at.

**Refining in 20 dimensions.** After reading the result in 20 dimensions, we ran the swarm again on the recorded answers of the 20 runs compared with LLaMEA, with its tests in 20 dimensions. Each run is compared with one on the same answers, with the same minutes, seed and number of agents, and its tests in 5. The answers are those that the model wrote for 5. The tests and what each outcome would let us say were fixed before these runs, and the final algorithms are scored on instances that nothing had used.

Refined in 20 dimensions, the algorithms score 0.2007 there; refined in 5, 0.0876. The difference is 0.1130 (95 % interval 0.0995 to 0.1265), it is positive in the 20 runs, and the test shows it ($p < 0.001$). The difference is 0.3727 on $f_1$–$f_5$. On the other 19 functions the score rises from 0.0737 to 0.1184, a difference of 0.0447, and it is higher in 19 of the 20 runs. The 0.0876 is not the 0.0921 of Table 4 of the paper, because these are runs on the recorded answers, scored on other instances.

The values found in 20 dimensions add 0.0509 to these algorithms (0.0336 to 0.0683, in the 20 runs; $p < 0.001$), which the test also shows, while those found in 5 add $-0.0040$ in 20 ($-0.0178$ to 0.0098). Therefore, part of what is missing in 20 dimensions comes from refining in 5. LLaMEA's final algorithms, designed in 5 dimensions, score 0.0976 on the same instances, 0.1031 lower than those refined in 20 (0.0835 to 0.1226). LLaMEA itself was run with its tests in 5 dimensions only.

## S6.13 Combinations of the functions, and the lowest run

MA-BBOB [7] joins several of the 24 functions into one, each with a weight, and gives it an optimum of its own. LLaMEA's repository stores 1,000 of these combinations. We took the hundred in rows 100 to 199, which join from 2 to 9 functions each. On them we scored the final algorithms of Table 3 of the paper, and LLaMEA's with our restart and bounds, in 5 dimensions, with 10,000 evaluations and 2 seeds for each combination, and with the same score. None of the 26,200 runs ended with an error.

Table S33 gives the means. The level of the test against LLaMEA is 0.025, and the other two tests are made only if it shows a difference. The table also gives the lowest final score of the runs of each system, on the 24 functions. The lowest of SwarmRefine with 72 agents is above 19 of LLaMEA's 20 final scores (18 with our restart and bounds) and 9 of LLaMEA-HPO's 10.

**Table S33:** Mean score on the 100 combinations, how many of them have a higher mean with 72 agents, and the lowest final score on the 24 functions among the runs of each system. A dash: not given.

| | Mean on the 100 combinations | SwarmRefine with 72 agents is higher on | Lowest final score |
|---|---|---|---|
| SwarmRefine, 72 agents | 0.7654 | | 0.5172 |
| SwarmRefine, 5 agents | 0.7436 | — | 0.4355 |
| SwarmRefine, 3 agents | 0.7397 | — | 0.4404 |
| Model alone | 0.7124 | 90 | 0.4056 |
| LLaMEA | 0.6723 | 97 | 0.3646 |
| LLaMEA, with our restart and bounds | 0.6762 | — | 0.3646 |
| LLaMEA's algorithms refined by the swarm | — | — | 0.4514 |
| LLaMEA-HPO | 0.6713 | 97 | 0.3899 |
| Tuned CMA-ES | 0.8595 | — | — |

## S6.14 The comparison by function

Table S34 gives the mean score of each system on each of the 24 functions. SwarmRefine with 72 agents scores higher than LLaMEA on 21 of them, and lower by at most 0.012 on $f_{19}$, $f_{23}$ and $f_{24}$.

By the five groups of BBOB functions, the two differ most on the ill-conditioned unimodal ones, $f_{10}$ to $f_{14}$ (0.7196 and 0.4892), and on those of low or moderate conditioning, $f_6$ to $f_9$ (0.7522 and 0.5897). They differ least on the multimodal ones with weak global structure, $f_{20}$ to $f_{24}$ (0.3110 and 0.2888). The tuned CMA-ES scores higher than SwarmRefine from $f_6$ to $f_{19}$, group by group, and within 0.005 of it in the other two groups.

**Table S34:** Mean score on each function in 5 dimensions over the runs of each system: 20, 10 of LLaMEA-HPO and one of the tuned CMA-ES. The darker the cell, the higher the score.

| | SwarmRefine, agents | | | | Model | Tuned | |
|---|---|---|---|---|---|---|---|
| Function | 72 | 5 | 3 | LLaMEA | alone | CMA-ES | LLaMEA-HPO |
| **Separable** | | | | | | | |
| $f_1$ | 0.914 | 0.907 | 0.897 | 0.901 | 0.903 | 0.962 | 0.908 |
| $f_2$ | 0.836 | 0.815 | 0.797 | 0.781 | 0.807 | 0.880 | 0.782 |
| $f_3$ | 0.322 | 0.298 | 0.234 | 0.296 | 0.257 | 0.261 | 0.200 |
| $f_4$ | 0.207 | 0.187 | 0.152 | 0.176 | 0.162 | 0.125 | 0.134 |
| $f_5$ | 0.964 | 0.963 | 0.956 | 0.956 | 0.963 | 0.991 | 0.934 |
| **Low or moderate conditioning** | | | | | | | |
| $f_6$ | 0.791 | 0.759 | 0.722 | 0.673 | 0.726 | 0.867 | 0.660 |
| $f_7$ | 0.841 | 0.785 | 0.795 | 0.683 | 0.708 | 0.941 | 0.703 |
| $f_8$ | 0.687 | 0.635 | 0.602 | 0.504 | 0.530 | 0.842 | 0.506 |
| $f_9$ | 0.689 | 0.642 | 0.610 | 0.498 | 0.538 | 0.853 | 0.502 |
| **High conditioning, unimodal** | | | | | | | |
| $f_{10}$ | 0.762 | 0.671 | 0.675 | 0.443 | 0.505 | 0.879 | 0.612 |
| $f_{11}$ | 0.799 | 0.721 | 0.726 | 0.502 | 0.570 | 0.903 | 0.646 |
| $f_{12}$ | 0.445 | 0.380 | 0.360 | 0.303 | 0.302 | 0.687 | 0.366 |
| $f_{13}$ | 0.709 | 0.628 | 0.612 | 0.426 | 0.510 | 0.852 | 0.516 |
| $f_{14}$ | 0.884 | 0.851 | 0.839 | 0.773 | 0.808 | 0.941 | 0.829 |
| **Multimodal, adequate global structure** | | | | | | | |
| $f_{15}$ | 0.150 | 0.133 | 0.141 | 0.135 | 0.126 | 0.372 | 0.141 |
| $f_{16}$ | 0.282 | 0.239 | 0.252 | 0.277 | 0.234 | 0.731 | 0.271 |
| $f_{17}$ | 0.585 | 0.553 | 0.543 | 0.456 | 0.505 | 0.865 | 0.505 |
| $f_{18}$ | 0.483 | 0.426 | 0.429 | 0.325 | 0.367 | 0.737 | 0.379 |
| $f_{19}$ | 0.214 | 0.208 | 0.207 | 0.226 | 0.206 | 0.335 | 0.223 |
| **Multimodal, weak global structure** | | | | | | | |
| $f_{20}$ | 0.323 | 0.323 | 0.317 | 0.291 | 0.318 | 0.205 | 0.293 |
| $f_{21}$ | 0.520 | 0.489 | 0.517 | 0.446 | 0.489 | 0.421 | 0.422 |
| $f_{22}$ | 0.419 | 0.400 | 0.413 | 0.411 | 0.407 | 0.348 | 0.409 |
| $f_{23}$ | 0.201 | 0.194 | 0.192 | 0.204 | 0.192 | 0.435 | 0.203 |
| $f_{24}$ | 0.091 | 0.089 | 0.088 | 0.092 | 0.087 | 0.126 | 0.094 |

# References


[1] Jacob de Nobel, Furong Ye, Diederick Vermetten, Hao Wang, Carola Doerr, and Thomas Bäck. IOHexperimenter: Benchmarking platform for iterative optimization heuristics. *Evolutionary Computation*, 32(3):205–210, 2024.

[2] Nikolaus Hansen, Anne Auger, Raymond Ros, Olaf Mersmann, Tea Tušar, and Dimo Brockhoff. COCO: a platform for comparing continuous optimizers in a black-box setting. *Optimization Methods and Software*, 36(1):114–144, 2021.

[3] F. Herrera, M. Lozano, and J. L. Verdegay. Tackling Real-Coded Genetic Algorithms: Operators and Tools for Behavioural Analysis. *Artificial Intelligence Review*, 12(4):265–319, 1998.

[4] Zohar Karnin, Tomer Koren, and Oren Somekh. Almost Optimal Exploration in Multi-Armed Bandits. In *Proceedings of the 30th International Conference on Machine Learning*, volume 28 of *Proceedings of Machine Learning Research*, pages 1238–1246. PMLR, 2013.

[5] Niki van Stein and Thomas Bäck. LLaMEA: A Large Language Model Evolutionary Algorithm for Automatically Generating Metaheuristics. *IEEE Transactions on Evolutionary Computation*, 29(2):331–345, 2025.

[6] Niki van Stein, Haoran Yin, Anna V. Kononova, Thomas Bäck, and Gabriela Ochoa. Behaviour Space Analysis of LLM-Driven Meta-Heuristic Discovery. In *Computational Intelligence*, Communications in Computer and Information Science, pages 367–385. Springer Nature Switzerland, 2026.

[7] Diederick Vermetten, Furong Ye, Thomas Bäck, and Carola Doerr. MA-BBOB: A Problem Generator for Black-Box Optimization Using Affine Combinations and Shifts. *ACM Transactions on Evolutionary Learning and Optimization*, 5(1):1–19, 2025.

[8] Alden H. Wright. Genetic Algorithms for Real Parameter Optimization. In *Foundations of Genetic Algorithms*, pages 205–218. Elsevier, 1991.



\end{document}